\pdfoutput=1

\documentclass[10pt,twocolumn,letterpaper]{article}

\usepackage[pagenumbers]{cvpr} %

\makeatletter
\renewcommand\paragraph{\@startsection{paragraph}{4}{\z@}{4pt plus 1pt minus 1pt}{-1em}{\normalfont\normalsize\bfseries}}
\makeatother

\usepackage{xspace}
\newcommand{\ours}{SpecDrive\xspace}

\usepackage{multirow}
\usepackage{colortbl}  %
\usepackage{tabularx}  %
\usepackage{adjustbox}

\usepackage{kotex}

\AtEndPreamble{%
  \crefname{table}{Table}{Tables}%
  \Crefname{table}{Table}{Tables}%
  \crefname{figure}{Fig.}{Figs.}%
  \Crefname{figure}{Fig.}{Figs.}%
}

\definecolor{cvprblue}{rgb}{0.21,0.49,0.74}
\usepackage[pagebackref,breaklinks,colorlinks,allcolors=cvprblue]{hyperref}

\def\confName{CVPR}
\def\confYear{2027}

\title{\ours: Selective Distillation from Perception Specialists \\ for End-to-End Driving}

\author{
Yongjae Cho$^{1*}$ \qquad Byounggun Park$^{1*}$ \qquad Kyungmin Kim$^{1*}$ \qquad Chanyoung Lee$^{1}$ \\
Minwoo Jung$^{2}$ \qquad Jinhee Na$^{2}$ \qquad Hawook Jeong$^{2}$ \qquad Soonmin Hwang$^{1\dagger}$ \\[0.6em]
$^{1}$Hanyang University, Korea \qquad $^{2}$RideFlux, Korea \\
{\tt\small $^{1}$\{dydwo706, okharry1, tnrud17, lcy1221, soonminh\}@hanyang.ac.kr} \\
{\tt\small $^{2}$\{minwooj40, jhna, hawook\}@rideflux.com}
}

\begin{document}
\maketitle
{\renewcommand{\thefootnote}{\fnsymbol{footnote}}
\footnotetext[1]{Equal contribution.}
\footnotetext[2]{Corresponding author.}}
\begin{abstract}

Standalone perception models encode object geometry and road structure, yet their representations are not optimized for trajectory planning. Transferring this knowledge to an end-to-end driving system requires identifying planning-relevant information and teaching the planner how to use it. We propose a selective distillation framework that transfers knowledge from pretrained detection and mapping models to a camera-only driving planner through two complementary objectives. Probe-Guided BEV KD trains planning-grounded probes on frozen teacher features to evaluate candidate trajectories, and uses them to selectively transfer only the BEV features and anchor-level responses that govern planning decisions. Refiner KD uses specialist teacher refiners built on the same frozen features to evaluate and correct the student's own candidate trajectories, directly supervising candidate scoring and refinement. With a ResNet-34 backbone, \ours achieves state-of-the-art results across benchmarks, reaching 93.2 PDMS (NAVSIM-v1) and 92.3 EPDMS (NAVSIM-v2) on \texttt{navtest}, 45.7 EPDMS on \texttt{navhard}, and 41.2 HD-Score on HUGSIM.
\end{abstract}

\section{Introduction}
\label{sec:intro}

\begin{figure}[t]
  \centering
  \includegraphics[width=\linewidth]{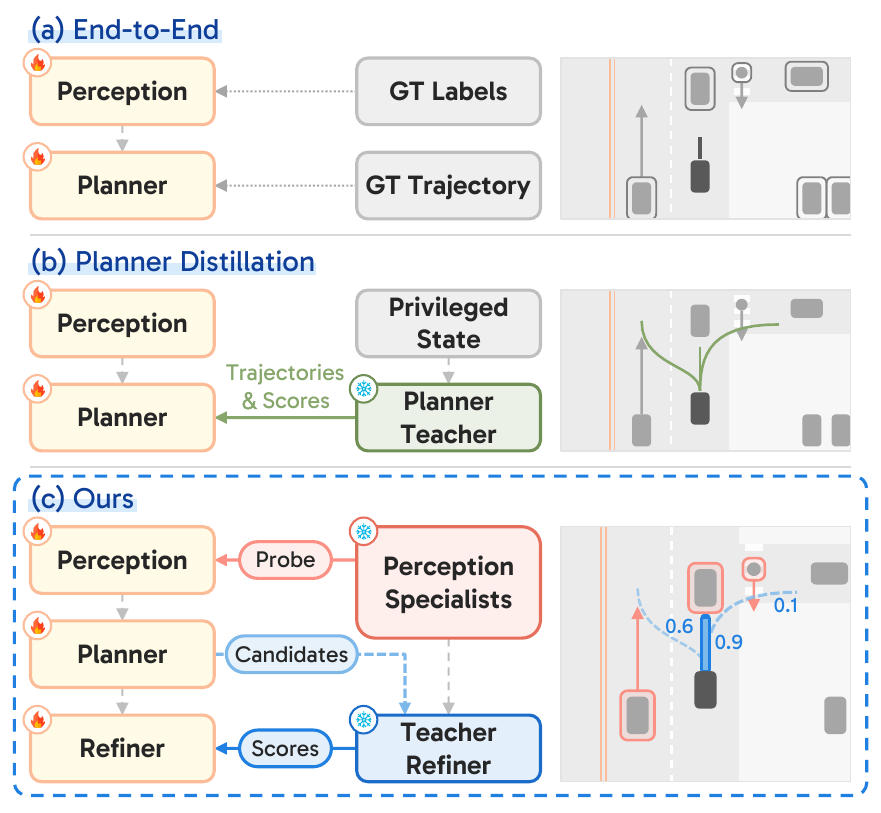}
  \caption{\textbf{Supervision paradigms.} (a) Ground-truth labels and trajectories. (b) A planner teacher's trajectories and scores. (c) Ours: perception specialists transfer planning-relevant cues to the student's perception through a probe, and a teacher refiner built on them scores the student's own candidates.}
  \label{fig:teaser}
\end{figure}

End-to-end driving models map sensor observations directly to a future trajectory~\cite{uniad,vad}. Many recent planners generate a set of candidate trajectories, score each one, and select the best~\cite{vadv2,hydramdp,sparsedrivev2,wote}. Each score is computed from the learned scene representation, so a cue that this representation misses cannot inform the decision. Often, a single cue separates similar candidates: a vehicle ahead may matter only to the faster of two candidates on the same path, and a road boundary only to a candidate shifted slightly toward it. A cue's importance thus depends not on its visual prominence but on whether it changes the ranking of the candidates, so even a small, distant, or subtle cue can decide the choice.

Existing methods shape this representation either with explicit perception tasks~\cite{uniad,vad,safedrive} (\cref{fig:teaser}a) or with latent objectives such as future prediction~\cite{law,ssr}. The former treats perception as auxiliary supervision under the premise that a planner that perceives better should plan better~\cite{prix}. Some methods do couple perception with planning, optimizing both end to end~\cite{uniad}, guiding perception with anchor trajectories~\cite{perception}, or reweighting perception losses with attention learned from the planning loss~\cite{perceive}. Yet standard perception losses still evaluate each prediction against annotated labels rather than whether a cue affects candidate rankings~\cite{pkl}, and reweighting these label-level objectives gives limited control over what a shared representation encodes~\cite{kd4mtl,universalrep}. Consequently, critical cues receive little explicit emphasis: better auxiliary perception need not yield better planning~\cite{safedrive}, and several planners remain competitive without perception labels~\cite{law,ssr,drivor}, even though planning supervision alone provides only sparse trajectory targets. Perception supervision is thus dense but largely blind to candidates, whereas planning supervision is targeted but sparse: what matters is not how much supervision the model receives, but which cues reach its decisions, and in what form.

A rich source of such cues lies in perception specialists, models each trained for a single task such as 3D detection~\cite{bevfusion,bevformer} or online mapping~\cite{mask2map,resmap}. They encode fine-grained object geometry and road structure that an end-to-end camera encoder trained on sparse trajectory targets tends to miss. Yet their predictions only approximate the annotations they were trained on, and output-level targets add little beyond those annotations compared with distilling intermediate features in informative regions~\cite{distilling,ligastereo}. In driving, feature distillation has likewise outperformed auxiliary BEV segmentation~\cite{thinktwice} and output-only distillation~\cite{cat}, a gain attributed to the decisions carried in the planner teacher's features~\cite{thinktwice}. Perception specialists hold the cues a planner misses but make no such decisions, and imitating all of their features draws in driving-irrelevant content~\cite{sam} and can even hurt~\cite{distilling,ligastereo}. We therefore keep the student's auxiliary supervision unchanged and distill mainly what trajectory evaluation selects: the cues that separate its candidates.

Existing distillation offers no such route for perception teachers. Perception teachers have mostly been distilled into perception students, transferring features or predictions selected by the teacher's standalone task~\cite{bevdistill,distillbev,mapkd}. End-to-end planners instead learn from planner teachers through the teacher's own plans, scores, or intermediate features~\cite{distilldrive,plankd,fpddrive} (\cref{fig:teaser}b). Neither selects perception features by how trajectories are evaluated, nor scores the student's own candidates directly. This matters because planning mistakes usually happen among close alternatives: a planner teacher shows which trajectory it favors, rather than the scene cues separating close options or how the student's own candidates compare (\cref{fig:teaser}b,c, right). We therefore ask \emph{what a planner should learn from perception teachers, and how that knowledge should enter its decisions}.

We answer both questions with \ours (\cref{fig:teaser}c), a camera-only planner trained by \emph{Selective Distillation}. It introduces two training-only objectives, one on the BEV representation and one on candidate decisions, both grounded in reading frozen teacher features through trajectory evaluation. \emph{Probe-Guided BEV KD} determines what to transfer. For each frozen teacher, a planning-grounded probe learns to score anchor trajectories from the teacher's BEV; it then both weights student--teacher BEV alignment by the regions and channels it relies on and aligns the anchor features and scores read from the student's BEV. {\emph{Refiner KD}} determines how this knowledge enters decisions. Refiner KD lets teacher refiners built on the frozen specialists' scores and laterally correct the student's own candidates, so that the student refiner learns not only how to judge them but also how to correct them.

\ours achieves 93.2 and 93.7 PDMS on NAVSIM-v1 \texttt{navtest} with ResNet-34 and ViT-S backbones, the former the best reported for a camera-only ResNet-34 planner. It also reaches 92.3 and 92.5 EPDMS on NAVSIM-v2 \texttt{navtest}, 45.7 EPDMS on \texttt{navhard}, and the best HD-Score on HUGSIM among the methods we re-evaluate.

Our contributions are as follows:
\begin{itemize}
  \item We complement auxiliary perception supervision by distilling perception specialists selectively around the cues that separate a planner's candidates.
    \item We propose Probe-Guided BEV KD, which selects BEV cues to transfer by their relevance to trajectory evaluation.
    \item We design Refiner KD, supervising the student refiner's scoring and correction on its own candidates with specialist teacher refiners.
  \item Our model achieves state-of-the-art performance on NAVSIM-v1, NAVSIM-v2, and HUGSIM, with ablations verifying the effectiveness of our distillation designs.
\end{itemize}

\section{Related Work}
\label{sec:related}

\begin{figure*}[t]
  \centering
  \includegraphics[width=1\textwidth]{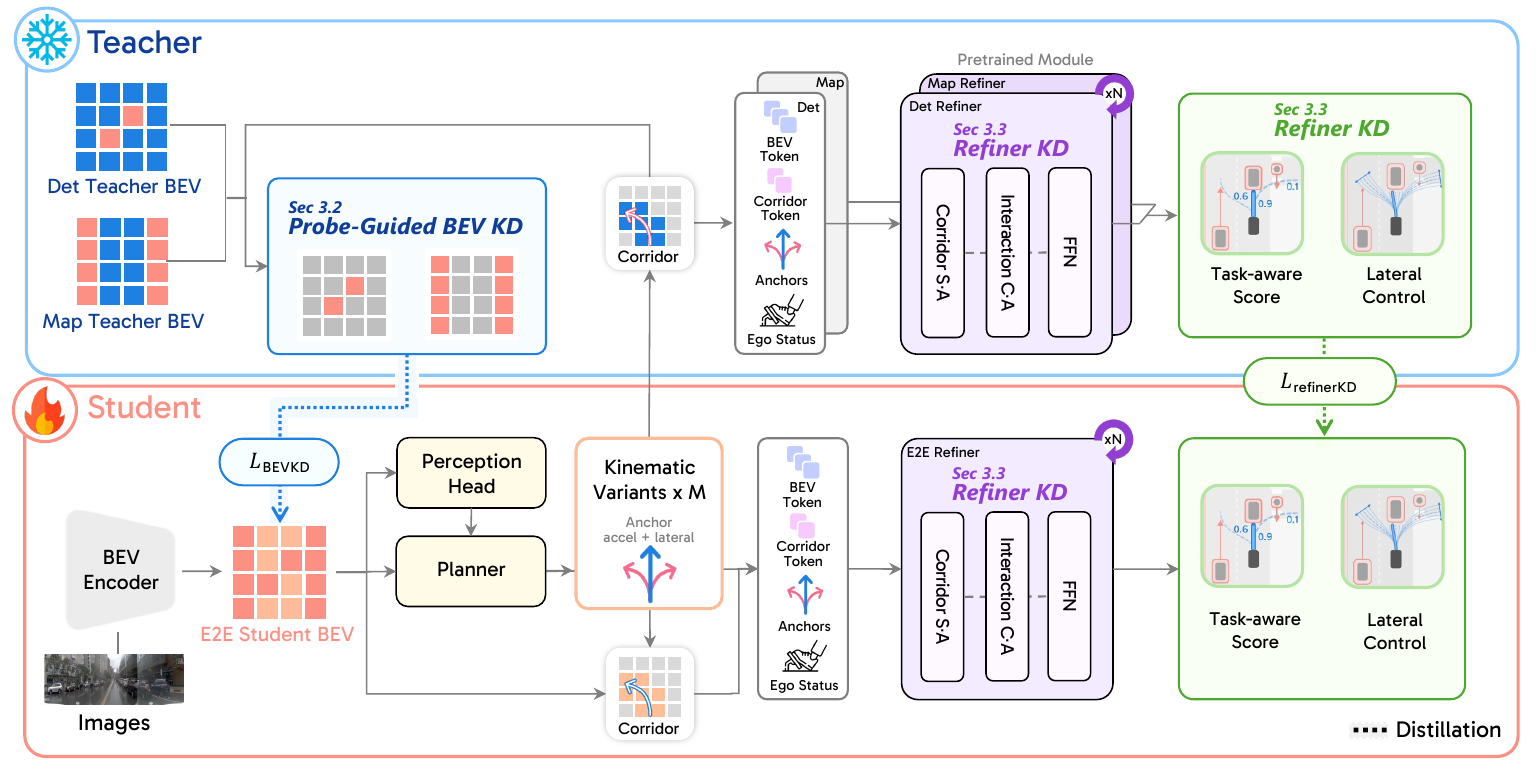}
  \caption{\textbf{Overview of \ours.} The student scores anchor trajectories, and a refiner scores and laterally corrects kinematic variants of the top candidates. During training, frozen detection and mapping teachers supervise the student BEV through \textbf{Probe-Guided BEV KD} (\cref{sec:method_kd}), weighted by a trajectory-scoring probe, and the refiner through \textbf{Refiner KD} (\cref{sec:method_refiner}), with teacher refiners scoring the same candidates.}
  \label{fig:arch}
\end{figure*}

\paragraph{End-to-End Autonomous Driving.}
\label{sec:related_e2e}
End-to-end planners typically learn perception and prediction together with planning~\cite{stp3,uniad,vad,sparsedrive,drivetransformer}, while others avoid perception annotations through latent objectives or planning supervision alone~\cite{uad,law,ssr,world4drive,drivor}. Many score candidate trajectories and select the best~\cite{vadv2,hydramdp,sparsedrivev2,drivesuprim,wote}, or generate and refine them~\cite{diffusiondrive,ipad,resad,gtrs}. In these candidate-based planners, each candidate is scored on the model's own representation and is thus bounded by what that representation captures, whether the scores are supervised by human demonstrations, rule-based metrics~\cite{vadv2,hydramdp,wote,drivesuprim,sparsedrivev2}, or self-distilled EMA targets~\cite{drivesuprim,gtrs}.

\paragraph{Distillation for End-to-End Driving.}
\label{sec:related_kd}
Most distillation methods for end-to-end driving transfer knowledge from teachers that make or evaluate driving decisions. In simulation, privileged experts that observe ground-truth states teach actions and trajectories~\cite{lbc,roach,tcp}, often while also supervising the student's intermediate features~\cite{roach,tcp,cat,thinktwice}, or serve as a frozen planner behind feature-aligned adapters~\cite{driveadapter}. On real-world logs, students distill rule-based scores over a trajectory vocabulary~\cite{hydramdp,hydramdppp}, simulator-selected or future-informed trajectories~\cite{drivejepa,fpddrive}, or the features and mode probabilities of a planner trained on annotated scene states~\cite{distilldrive}. Others compress a larger planner or full-stack model~\cite{plankd,tinybev} or distill VLMs and LLMs~\cite{dima,vlmad,verdi,evodrivevla}. Across these approaches, the teacher remains a driving planner, evaluator, or language model rather than a standalone perception specialist. Where perception specialists have been used~\cite{fmnet}, the student imitated their features indiscriminately without task selection, which can under-perform auxiliary perception supervision~\cite{sam}.

\paragraph{Transferring Perception Knowledge to Planners.}
\label{sec:related_perc}
Beyond their own auxiliary tasks, planners have mostly acquired perception knowledge from other models at the output level, reproducing, for example, the projected boxes of an open-set detector~\cite{uad} or the pseudo semantic labels of a segmentation model~\cite{world4drive}. Feature-level transfer has mainly targeted perception students: knowledge distillation~\cite{hinton,fitnets} has moved the knowledge of LiDAR or fusion detectors into camera detectors~\cite{bevdistill,distillbev,unidistill,simdistill,memdistill,x3kd}, typically by imitating features within ground-truth foreground regions~\cite{bevdistill,distillbev}, and has been extended to online mapping~\cite{mapdistill,mapkd} and to multi-task networks built from single-task specialists~\cite{kd4mtl,universalrep}. In each case, the student solves the teacher’s own task, so that task rather than planning decides what is transferred. A recent planner routes frozen foundation-model priors at the scene level using rule-based scores of drafts made with each prior~\cite{perceptdrive}. We instead transfer dense BEV features from detection and mapping specialists into a planner, weighted by a probe that scores trajectories from the teacher BEV rather than by foreground masks~\cite{bevdistill,distillbev} or a planner teacher's bottleneck~\cite{plankd}; teacher refiners built on the same specialists further score and laterally refine the student's own candidates.

\section{Method}
\label{sec:method}

We aim to transfer planning-relevant knowledge from pretrained perception models into an end-to-end planner.
Because perception models are trained without planning objectives, effective transfer requires capturing both \emph{what} scene features matter and \emph{how} to read them for trajectory decisions.
As shown in \cref{fig:arch}, our student pairs a \emph{base planner} (\cref{sec:method_prelim}), which proposes anchor trajectories from a BEV feature $F_s$, with a \emph{trajectory refiner} (\cref{sec:method_refiner}) that rescores and laterally refines the top candidates.
During training, frozen 3D detection ($b=\text{det}$) and online mapping ($b=\text{map}$) teachers guide both modules through \emph{Probe-Guided BEV KD} (\cref{sec:method_kd}) on $F_s$ and \emph{Refiner KD} (\cref{sec:method_refiner}) on the refiner.
We refer to the two objectives together as \emph{Selective Distillation}.

\subsection{Base Planner}
\label{sec:method_prelim}
Given sensor observations $\mathcal{O}$, the driving command, and the ego status, an end-to-end planner predicts a future trajectory $\tau=\{(x_t,y_t,\psi_t)\}_{t=1}^{T_f}$.
Our student encodes multi-view camera images into a BEV feature $F_s \in \mathbb{R}^{HW \times C}$ and attaches two auxiliary heads to it, one for 3D detection and motion prediction and one for drivable-area segmentation, both supervised by ground-truth labels.

\begin{figure}[t]
  \centering
  \includegraphics[width=0.43\textwidth]{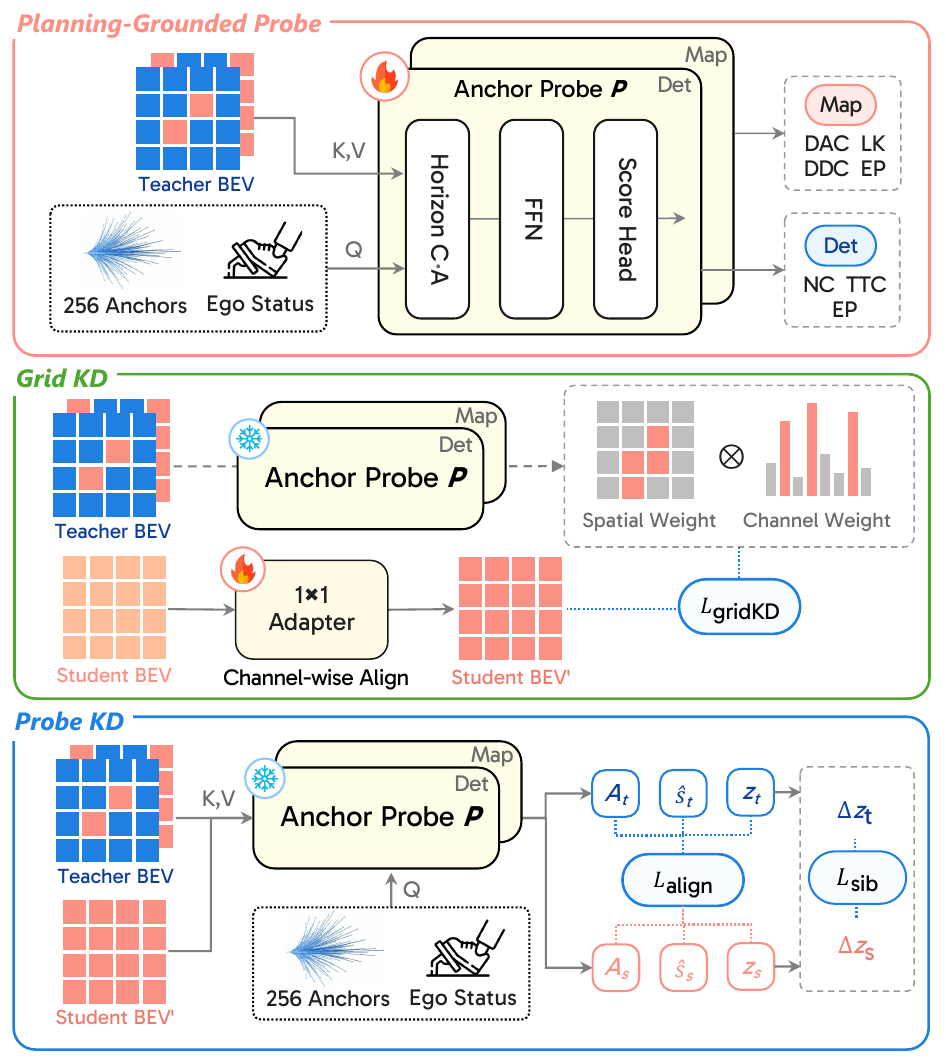}
  \caption{\textbf{Probe-Guided BEV KD.} An anchor probe $P_b$,  trained on each frozen teacher BEV, provides spatial and channel weights for \textbf{Grid KD} and aligns anchor responses in \textbf{Probe KD}.}
  \label{fig:bev_kd}
\end{figure}

{For planning, we score a fixed set of anchor trajectories, using the PDM score formula~\cite{navsim,hydramdp} as the scoring rule.}
Each of $K$ fixed anchor trajectories $\{\tau_k\}_{k=1}^{K}$ is encoded together with the driving command and ego status into an anchor embedding, forming $Q \in \mathbb{R}^{K \times C}$, which attends to $F_s$ and to the outputs of the auxiliary heads.
From each embedding, the planner predicts an offset $\Delta\tau_k$, an imitation score $s^{\text{im}}_k$, and sub-scores $\hat{s}^{m}_k$ for rule-based driving metrics $m$ such as collision, drivable-area compliance, and progress; the offset and imitation score are supervised by the human trajectory, and the sub-scores by the oracle sub-scores of each anchor from a rule-based evaluator.
At inference, it selects the anchor $k^*$ with the highest weighted combination $S_k$ of these scores and outputs $\tau_{k^*}+\Delta\tau_{k^*}$, while the top-ranked candidates under $S_k$ are passed to the refiner (\cref{sec:method_refiner}).
We refer to this model, without distillation or refinement, as the base planner.

\subsection{Probe-Guided BEV KD}
\label{sec:method_kd}
While the auxiliary heads in our base planner (\cref{sec:method_prelim}) regularize the student BEV at the label level, training a compact encoder end-to-end with sparse trajectory targets still struggles to capture the fine-grained 3D geometry and road cues that separate similar candidate trajectories.
Pretrained perception specialists offer rich domain priors for 3D object detection and online map construction, yet not all of their dense features matter for driving decisions.
To isolate and transfer the cues that govern candidate choices, we propose \textbf{Probe-Guided BEV KD} (\cref{fig:bev_kd}).
Rather than mimicking raw teacher features uniformly, a domain-specific \emph{Planning-Grounded Probe} ($P_b$) acts as a planning lens on each frozen teacher BEV to pinpoint candidate-critical regions, channels, and trajectory responses, guiding both \emph{Grid KD} in BEV space and \emph{Probe KD} in query space.

\paragraph{Planning-Grounded Probe.}
Because perception teachers are trained independently of planning, their BEV features do not explicitly indicate which spatial regions or feature channels govern trajectory safety.
To uncover this structure, we attach a multi-head cross-attention anchor probe $P_b$ to each frozen teacher BEV $F_t^{(b)}$ and query it with $K$ anchor queries (encoded as in \cref{sec:method_prelim}; \cref{fig:bev_kd}, top).
Since all anchors overlap near the ego vehicle and diverge over longer horizons, sharing the same full-trajectory scope across heads blends near- and far-range cues.
We therefore partition the attention heads across distinct temporal horizons $\mathcal{T}_h$ and corridor widths $\sigma_h$, covering near-field, mid-field, far-field, and full-horizon zones.
For head $h$, anchor $k$, and BEV cell $u$, cross-attention is modulated by a horizon-specific Gaussian corridor bias:
\begin{equation}
  A_{h,k,u}^{(b)} = \operatorname{Softmax}_u \!\left( \frac{\mathbf{q}_{h,k} \mathbf{k}_{h,u}^\top}{\sqrt{C_h}} - \frac{\gamma_h^{(b)}}{2\sigma_h^2} d_{h,k,u}^2 \right),
  \label{eq:horizon_attn}
\end{equation}
where $C_h$ is the per-head channel dimension, $d_{h,k,u}$ is the minimum distance from cell $u$ to anchor $k$ within horizon $\mathcal{T}_h$, and $\gamma_h^{(b)} > 0$ is a sigmoid-bounded learnable gate.
To prevent the probe from memorizing safety scores solely from static anchor geometry, we omit the query skip-connection and predict domain-specific oracle sub-scores purely from the attended BEV features (e.g., collision and time-to-collision for detection; drivable area and lane keeping for mapping), projecting dense perception features into a planning-grounded reference space.

\paragraph{Grid KD.}
To transfer spatial scene structure without wasting student capacity on background clutter, Grid KD aligns the $1\times 1$ adapted student BEV $\hat{F}_s$ with $F_t^{(b)}$ using probe-guided spatial and channel importance weights (\cref{fig:bev_kd}, middle).
Specifically, the probe's key-value projection weights induce channel importance $w_{\text{ch}}^{(b)}$, while combining a uniform grid baseline with the corridor around the top-ranked trajectories and the probe's cross-attention (aggregated across anchors by trajectory proximity, coverage, and safety risk) defines spatial importance $w_{\text{cor}}^{(b)}$.
Weighting both the cell-wise difference $D_u = \hat{F}_{s,u} - F_{t,u}^{(b)}$ and its spatial gradients ($\nabla$) by $w_{\text{ch}}^{(b)}$ and $w_{\text{cor}}^{(b)}$ selectively distills planning-critical obstacles and road boundaries:
\begin{equation}
  \mathcal{L}_{\text{grid}}^{(b)} = \sum_{u} w_{\text{cor},u}^{(b)} \Big( \|D_u\|_{w_{\text{ch}}}^2 + \lambda_g \|\nabla D_u\|_{w_{\text{ch}}}^2 \Big),
  \label{eq:stream1}
\end{equation}
where $\|\mathbf{v}\|_{w_{\text{ch}}}^2 = \sum_{c=1}^C w_{\text{ch},c}^{(b)} v_c^2$ is the channel-weighted $L_2$ norm and $\lambda_g$ weights the spatial-gradient term.

\paragraph{Probe KD.}
While Grid KD aligns local BEV geometry, Probe KD ensures that the student BEV supports fine-grained trajectory discrimination when queried by the shared frozen probe $P_b$ (\cref{fig:bev_kd}, bottom).
Feeding $\hat{F}_s$ through $P_b$ yields student anchor features $z_s$, attention maps $A_s$, and safety predictions $\hat{\rho}_s$, along with teacher counterparts $(z_t, A_t, \hat{\rho}_t)$.
As illustrated in \cref{sec:intro}, candidates sharing a path at different speeds can be separated by a single cue that only the faster one reaches, such as an obstacle ahead or a boundary in the braking zone.
We therefore complement anchor-wise response alignment $\mathcal{L}_{\text{align}}^{(b)}$ across $(z, A, \hat{\rho})$ with a pairwise sibling term matching the teacher's relative feature shift $\Delta_{ij} z = z_j - z_i$ over such same-path anchor pairs $(i, j) \in \mathcal{S}$:
\begin{equation}
  \mathcal{L}_{\text{probe}}^{(b)} = \mathcal{L}_{\text{align}}^{(b)} + \lambda_{\text{sib}} \sum_{(i,j) \in \mathcal{S}} \pi_{ij} \, \ell\big(\Delta_{ij} z_s, \Delta_{ij} z_t\big),
  \label{eq:stream2}
\end{equation}
where $\ell(\cdot,\cdot)$ measures feature distance, $\pi_{ij}$ weights pairs by anchor importance and safety gap, and $\lambda_{\text{sib}}$ balances the sibling term.

\subsection{Candidate Scoring and Refinement}
\label{sec:method_refiner}
We define a trajectory refiner as a second stage that operates on the base planner's proposals rather than on all anchors.
For each candidate trajectory derived from these proposals, it predicts the rule-based sub-scores from the BEV features along the candidate's path and corrects the path.
Scoring all $K$ anchors from ego-centric queries (\cref{sec:method_prelim}) lacks fine-grained spatial resolution along individual candidate paths, while BEV feature alignment (\cref{sec:method_kd}) transfers scene structure without directly supervising how perceptual cues translate into safety judgments or corrective steering.
Our refiner addresses the first by reading the BEV in a corridor along each candidate path, and Refiner KD addresses the second.

\paragraph{Trajectory Refiner.}

Each of the base planner's top-ranked proposals is expanded with $M$ kinematic variants that alter its acceleration or shift it laterally, yielding the candidates $\tau_c$.
Speed is thus chosen by comparing scored candidates, as in PDM-Closed~\cite{pdmclosed}, rather than regressed, since a learned deceleration offset was rarely activated in our preliminary experiments.
For each expanded candidate $\tau_c$, our refiner $R$ extracts coarse global BEV tokens via spatial pooling, corridor tokens that each summarize a lateral cross-section of the corridor at one position along the path, and a trajectory-ego token.
A Transformer decoder applies self-attention over the trajectory and corridor tokens before cross-attending to the global BEV tokens, predicting rule-based sub-scores $\hat{\mathbf{p}}_c = \{\hat{p}_c^m\}$ and lateral control offsets $\mathbf{e}_c$ that deform $\tau_c$ into a refined trajectory $\tau'_c$.

\paragraph{Domain-Specific Teacher Refiners.}
Its training candidates $\mathcal{C}_t$, a per-scene subset of the fixed anchors (\cref{sec:method_prelim}) and their kinematic variants, do not depend on the student, so their oracle sub-score labels $y_c^m$ are precomputed offline with the official NAVSIM scorer.
To prevent teachers from hallucinating out-of-domain cues from static trajectory priors, we supervise each teacher refiner $R_t^{(b)}$ only on the sub-scores that match its perception task, denoted $\mathcal{M}_b$: agent-related ones such as collision for detection, road-related ones such as drivable-area compliance for mapping, and ego progress for both.
As candidates have no ground-truth lateral correction, lateral controls are supervised, on the unperturbed anchors near the human trajectory, by a differentiable surrogate loss $\mathcal{L}_{\text{sur}}$ penalizing soft collisions, off-road excursions, progress loss, and kinematic violations:
\begin{equation}
  \mathcal{L}_{\text{ref}}^{(b)} = \frac{1}{|\mathcal{C}_t|} \sum_{c \in \mathcal{C}_t} \Big( \operatorname{BCE}_{\mathcal{M}_b}\big(\hat{\mathbf{p}}_{t,c}, \mathbf{y}_c\big) + \lambda_{\text{sur}} \mathcal{L}_{\text{sur}}(\tau'_{t,c}) \Big),
  \label{eq:stage1_refiner}
\end{equation}
where $\operatorname{BCE}_{\mathcal{M}_b}$ applies per-metric binary cross-entropy to the sub-scores in $\mathcal{M}_b$.

\paragraph{Refiner KD.}
During end-to-end student training, the student refiner $R_s$ operates on-policy on the base planner's own top proposals and variants $\mathcal{C}_s$.
Evaluating the frozen teacher refiners on the same student candidates $\mathcal{C}_s$ yields Refiner KD:
\begin{equation}
  \mathcal{L}_{\text{ref-kd}} = \frac{1}{|\mathcal{C}_s|} \sum_{c \in \mathcal{C}_s} \Big( \operatorname{KL}\big(\tilde{\mathbf{p}}_{c} \| \hat{\mathbf{p}}_{s,c}\big) + \lambda_{\text{lat}} \| \mathbf{e}_{s,c} - \bar{\mathbf{e}}_{c} \|_1 \Big),
  \label{eq:refiner_kd}
\end{equation}
where $\operatorname{KL}$ denotes per-metric binary KL over the distilled sub-scores $\mathcal{M}_{\text{kd}}$, which exclude comfort; the calibrated teacher probabilities $\tilde{\mathbf{p}}_{c}$ are routed by domain, with agent-related sub-scores from detection, road-related ones from mapping, and progress and the lateral target $\bar{\mathbf{e}}_{c}$ from their mean. The surrogate loss, the refiner architecture and training details, and our preliminary experiments with a learned longitudinal offset are detailed in the supplementary material.

\subsection{Training and Inference}
\label{sec:method_train}
\paragraph{Teacher preparation.}
Before student training, the pretrained detection and mapping teachers are frozen and their BEV features $F_t^{(b)}$ are cached once; each teacher refiner $R_t^{(b)}$ is then fit on these cached features alone with \cref{eq:stage1_refiner} and frozen, without running the teacher backbones or the student.

\paragraph{Student training.}
The student is trained end to end.
Each probe $P_b$ is trained alongside the student on its frozen teacher BEV with its own planning loss $\mathcal{L}_{P_b}$ (\cref{sec:method_kd}), while the distillation losses pass no gradient into it.
The student refiner $R_s$ operates on the base planner's own top proposals and their variants $\mathcal{C}_s$; candidate poses are detached, and refiner gradients reach the shared BEV $F_s$ but bypass the planning and auxiliary heads.
An asynchronous evaluator scores $\mathcal{C}_s$ with a one-epoch lag to provide on-policy labels.
The total objective is
\begin{equation}
  \begin{aligned}
  \mathcal{L} = {}& \mathcal{L}_{\text{base}} + \mathcal{L}_{\text{ref}}^{(s)} + \mathcal{L}_{\text{ref-kd}} \\
  &+ \sum_{b \in \{\text{det}, \text{map}\}} \Big( \mathcal{L}_{\text{grid}}^{(b)} + \mathcal{L}_{\text{probe}}^{(b)} + \mathcal{L}_{P_b} \Big),
  \end{aligned}
  \label{eq:total}
\end{equation}
where $\mathcal{L}_{\text{base}}$ comprises the planning losses (offset, imitation, and sub-scores; \cref{sec:method_prelim}) and the auxiliary detection and segmentation losses, and $\mathcal{L}_{\text{ref}}^{(s)}$ applies \cref{eq:stage1_refiner} to $R_s$ on $\mathcal{C}_s$ over all four metrics with the on-policy labels.
Loss weights are given in the supplementary material.

\paragraph{Inference.}
All teacher modules, including the probes and teacher refiners, are discarded.
The base planner ranks the anchors, each of its top-ranked proposals is expanded with $M$ kinematic variants (\cref{sec:method_refiner}), and the student refiner scores and refines every resulting candidate; the refined trajectory $\tau'_{s,c^*}$ of the highest-scoring candidate $c^* = \arg\max_c S_c$ is output.

\section{Experiments}
\label{sec:exp}

\subsection{Benchmarks}
\label{sec:exp_benchmarks}

\paragraph{NAVSIM.}
NAVSIM-v1~\cite{navsim} is a real-world, non-reactive benchmark built on
OpenScene~\cite{openscene}, a compact redistribution of nuPlan~\cite{nuplan}. It provides
360-degree sensor coverage annotated at 2\,Hz with HD maps and 3D boxes and focuses on
intention-changing scenarios. We train on the official \texttt{navtrain} split and
evaluate on \texttt{navtest} (12{,}146 scenes). Its metric, the Predictive Driver Model
Score (PDMS), multiplies no-at-fault collision (NC) and drivable-area compliance (DAC)
penalties with a weighted average of time-to-collision (TTC), comfort (Comf.), and ego
progress (EP).

NAVSIM-v2~\cite{navsimv2} moves the benchmark toward closed-loop conditions with a
two-stage protocol: stage~2 re-evaluates a plan on perturbed, synthetically rendered
observations of the state reached in stage~1, exposing compounding errors. Its metric,
EPDMS, refines PDMS by adding driving-direction compliance (DDC) and traffic-light
compliance (TLC) as multiplicative terms and by scoring lane keeping (LK), history
comfort (HC), and extended comfort (EC) in addition to TTC and EP. We report both the
updated official metric after the human-behavior filtering fix (EPDMS) and the initial
evaluation code prior to the fix (EPDMS$^\ast$) for fair comparison with earlier works.

\paragraph{HUGSIM.}
HUGSIM~\cite{hugsim} is a photorealistic closed-loop benchmark whose 345 pre-challenge
routes are reconstructed from KITTI-360~\cite{kitti360}, nuScenes~\cite{nuscenes},
PandaSet~\cite{pandaset}, and Waymo~\cite{waymo}, spanning four datasets and four
difficulty levels. The ego is controlled by the planner while the
environment and surrounding agents evolve in closed loop. We follow the zero-shot
protocol, apply no HUGSIM-specific training, and report no collision (NC),
drivable-area compliance (DAC), time-to-collision (TTC), comfort (COM), route completion (RC), and the HUGSIM
driving score (HD-Score). Scores are averaged over the routes of each dataset--difficulty
pair and then equally over the 16 groups.

\subsection{Implementation Details}
\label{sec:exp_impl}
Our student takes three front cameras (\texttt{f0}, \texttt{l0}, \texttt{r0}) from the current and previous frames ($0.5$\,s apart) at $768\times432$, encodes them via an ImageNet-initialized ResNet-34 (or a DINOv2 ViT-S/14~\cite{dinov2} for the ViT-S variant) and a BEVFormer-style temporal encoder into a $100\times100\times256$ BEV grid over $0\text{--}64$\,m ahead and $\pm32$\,m laterally ($0.64$\,m cells), and attaches two auxiliary heads for 3D detection/motion and drivable-area segmentation.

During training, BEVFusion and ReSMap, both trained only on \texttt{navtrain}, act as frozen teachers (with offline teacher refiners), and the student is trained end-to-end on the 85k \texttt{navtrain} training samples for 30 epochs on 8 GPUs (global batch 128).
Preprocessing, optimizer, and schedule details are provided in the supplementary material.

\begin{table}[!t]
  \centering
  \caption{Comparison on NAVSIM-v1 \texttt{navtest} (camera-only, ResNet-34 unless noted). $^\dagger$: trained on 103k \texttt{navtrain} samples (vs.\ 85k). \textbf{Bold}: best per column; \underline{underline}: second-best PDMS.}
  \label{tab:main_navtest}
  \footnotesize
  \setlength{\tabcolsep}{3pt}
  \begin{adjustbox}{max width=\columnwidth}
  \begin{tabular}{l|*{5}{c}|c}
    \toprule
    Method & NC$\uparrow$ & DAC$\uparrow$ & TTC$\uparrow$ & Comf.$\uparrow$ & EP$\uparrow$ & \cellcolor{gray!20}PDMS$\uparrow$ \\
    \midrule
    Human~\cite{navsim} & 100 & 100 & 100 & 99.9 & 87.5 & \cellcolor{gray!20}94.8 \\
    \midrule
    UniAD~\cite{uniad} & 97.8 & 91.9 & 92.9 & \textbf{100} & 78.8 & \cellcolor{gray!20}83.4 \\
    Hydra-MDP++~\cite{hydramdppp} & 97.6 & 96.0 & 93.1 & \textbf{100} & 80.4 & \cellcolor{gray!20}86.6 \\
    MeanFuser~\cite{meanfuser} & 98.6 & 97.0 & 95.0 & \textbf{100} & 82.8 & \cellcolor{gray!20}89.0 \\
    DriveSuprim$^\dagger$~\cite{drivesuprim} & 97.8 & 97.3 & 93.6 & \textbf{100} & 86.7 & \cellcolor{gray!20}89.9 \\
    iPad~\cite{ipad} & 98.6 & 98.3 & 94.9 & \textbf{100} & 88.0 & \cellcolor{gray!20}91.7 \\
    SparseDriveV2~\cite{sparsedrivev2} & 98.5 & 98.4 & 95.0 & 99.9 & 88.6 & \cellcolor{gray!20}92.0 \\
    DriveSuprim {\scriptsize(V2-99)}$^\dagger$~\cite{drivesuprim} & 98.0 & 98.2 & 94.2 & \textbf{100} & 90.0 & \cellcolor{gray!20}92.1 \\
    DrivoR {\scriptsize(ViT-S)}~\cite{drivor} & \textbf{98.9} & 98.3 & \textbf{96.2} & \textbf{100} & 89.1 & \cellcolor{gray!20}93.1 \\
    \midrule
    \ours & 98.6 & \textbf{98.8} & 94.5 & \textbf{100} & 91.5 & \cellcolor{gray!20}\underline{93.2} \\
    {\ours} {\scriptsize(ViT-S)} & 98.8 & \textbf{98.8} & 95.4 & \textbf{100} & \textbf{91.8} & \cellcolor{gray!20}\textbf{93.7} \\
    \bottomrule
  \end{tabular}
  \end{adjustbox}
\end{table}

\begin{table*}[!t]
  \centering
  \caption{Comparison on NAVSIM-v2 \texttt{navtest} (ResNet-34 unless noted). EPDMS$^\ast$: original evaluator; EPDMS: corrected evaluator; $^\dagger$: version unspecified. \textbf{Bold} / \underline{underline}: best / second-best EPDMS$^\ast$ and EPDMS.}
  \label{tab:epdms_navtest}
  \footnotesize
  \begin{adjustbox}{max width=\textwidth}
  \begin{tabular}{l|ccccccccc|cc}
    \toprule
    Method & NC$\uparrow$ & DAC$\uparrow$ & DDC$\uparrow$ & TLC$\uparrow$ & EP$\uparrow$ & TTC$\uparrow$ & LK$\uparrow$ & HC$\uparrow$ & EC$\uparrow$ & \cellcolor{gray!10}EPDMS$^\ast\uparrow$ & \cellcolor{gray!20}EPDMS$\uparrow$ \\
    \midrule
    TransFuser~\cite{transfuser} & 96.9 & 89.9 & 97.8 & 99.7 & 87.1 & 95.4 & 92.7 & 98.3 & 87.2 & \cellcolor{gray!10}76.7 & \cellcolor{gray!20}-- \\
    Hydra-MDP++~\cite{hydramdppp} & 97.2 & 97.5 & 99.4 & 99.6 & 83.1 & 96.5 & 94.4 & 98.2 & 70.9 & \cellcolor{gray!10}81.4 & \cellcolor{gray!20}-- \\
    iPad~\cite{ipad} & 98.7 & 97.8 & 99.1 & {99.8} & 84.0 & 98.0 & 96.0 & 98.0 & 68.2 & \cellcolor{gray!10}84.1 & \cellcolor{gray!20}-- \\
    ResAD~\cite{resad} & 97.8 & 97.2 & 99.5 & {99.8} & 88.2 & 96.9 & 97.0 & {98.4} & 88.2 & \cellcolor{gray!10}85.5$^\dagger$ & \cellcolor{gray!20}-- \\
    DriveSuprim {\scriptsize (ViT-L)}~\cite{drivesuprim} & 98.4 & 98.6 & {99.6} & {99.8} & {90.5} & 97.8 & 97.0 & 98.3 & 78.6 & \cellcolor{gray!10}87.1 & \cellcolor{gray!20}-- \\
    SafeDrive~\cite{safedrive} & {99.5} & 99.0 & {99.7} & {99.9} & 88.6 & {98.9} & {97.5} & 98.2 & 81.9 & \cellcolor{gray!10}87.5$^\dagger$ & \cellcolor{gray!20}-- \\
    DiffusionDriveV2~\cite{diffusiondrivev2} & 97.7 & 96.6 & 99.2 & {99.8} & 88.9 & 97.2 & 96.0 & 97.8 & {91.0} & \cellcolor{gray!10}85.5 & \cellcolor{gray!20}87.5 \\
    WoTE~\cite{wote} & 98.5 & 96.8 & 98.8 & {99.8} & 86.1 & 97.9 & 95.5 & 98.3 & 82.9 & \cellcolor{gray!10}-- & \cellcolor{gray!20}87.7 \\
    MeanFuser~\cite{meanfuser} & 98.3 & 97.2 & {99.6} & {99.8} & 87.6 & 97.4 & 97.3 & 98.3 & 88.2 & \cellcolor{gray!10}-- & \cellcolor{gray!20}89.5 \\
    SparseDriveV2~\cite{sparsedrivev2} & 98.1 & 98.1 & {99.6} & {99.8} & {91.1} & 97.3 & 96.9 & 98.2 & 78.4 & \cellcolor{gray!10}86.7 & \cellcolor{gray!20}90.1 \\
    CLOVER {\scriptsize (ViT-S)}~\cite{clover} & {99.4} & {99.3} & 99.5 & {99.8} & 86.9 & {98.9} & 95.2 & 98.2 & 75.5 & \cellcolor{gray!10}87.2 & \cellcolor{gray!20}90.4 \\
    WA-JEPA {\scriptsize (ViT-L)}~\cite{wajepa} & {99.4} & 98.2 & {99.7} & {99.9} & 87.8 & {98.9} & {98.3} & 98.3 & 88.1 & \cellcolor{gray!10}-- & \cellcolor{gray!20}91.7 \\

    \midrule

    \ours & 98.8 & {99.3} & 99.2 & 99.7 & 90.1 & 98.4 & 95.7 & {100.0} & {90.7} & \cellcolor{gray!10}\underline{88.4} & \cellcolor{gray!20}\underline{92.3} \\
    \ours{} {\scriptsize (ViT-S)} & 99.1 & {99.1} & 99.3 & 99.7 & 89.8 & {98.7} & 96.0 & {100.0} & 90.6 & \cellcolor{gray!10}\textbf{88.7} & \cellcolor{gray!20}\textbf{92.5} \\
    \bottomrule
  \end{tabular}
  \end{adjustbox}
\end{table*}

\subsection{Results on NAVSIM}
\label{sec:exp_navsim}

\paragraph{NAVSIM-v1.}
On NAVSIM-v1 (\Cref{tab:main_navtest}), our ResNet-34 model reaches 93.2 PDMS, improving by
1.2 points over the strongest ResNet-34 baseline (SparseDriveV2, 92.0) and approaching
the human reference (94.8). Under the ViT-S backbone, \ours reaches 93.7 PDMS, surpassing
DrivoR (93.1) by 0.6 points at the same backbone.

\paragraph{NAVSIM-v2.}
On \texttt{navtest} (\Cref{tab:epdms_navtest}), \ours achieves the highest corrected EPDMS
under both backbones: 92.3 with ResNet-34 (+2.2 over ResNet-34 SparseDriveV2, 90.1) and
92.5 with ViT-S (+2.1 over ViT-S CLOVER, 90.4, and +0.8 over ViT-L WA-JEPA, 91.7). On
\texttt{navhard} (\Cref{tab:navhard}), where all entries use a ResNet-34 backbone, \ours
also leads in corrected EPDMS (45.7, +9.1 over DriveSuprim).

\begin{figure}[!t]
    \centering
    \includegraphics[width=\columnwidth]{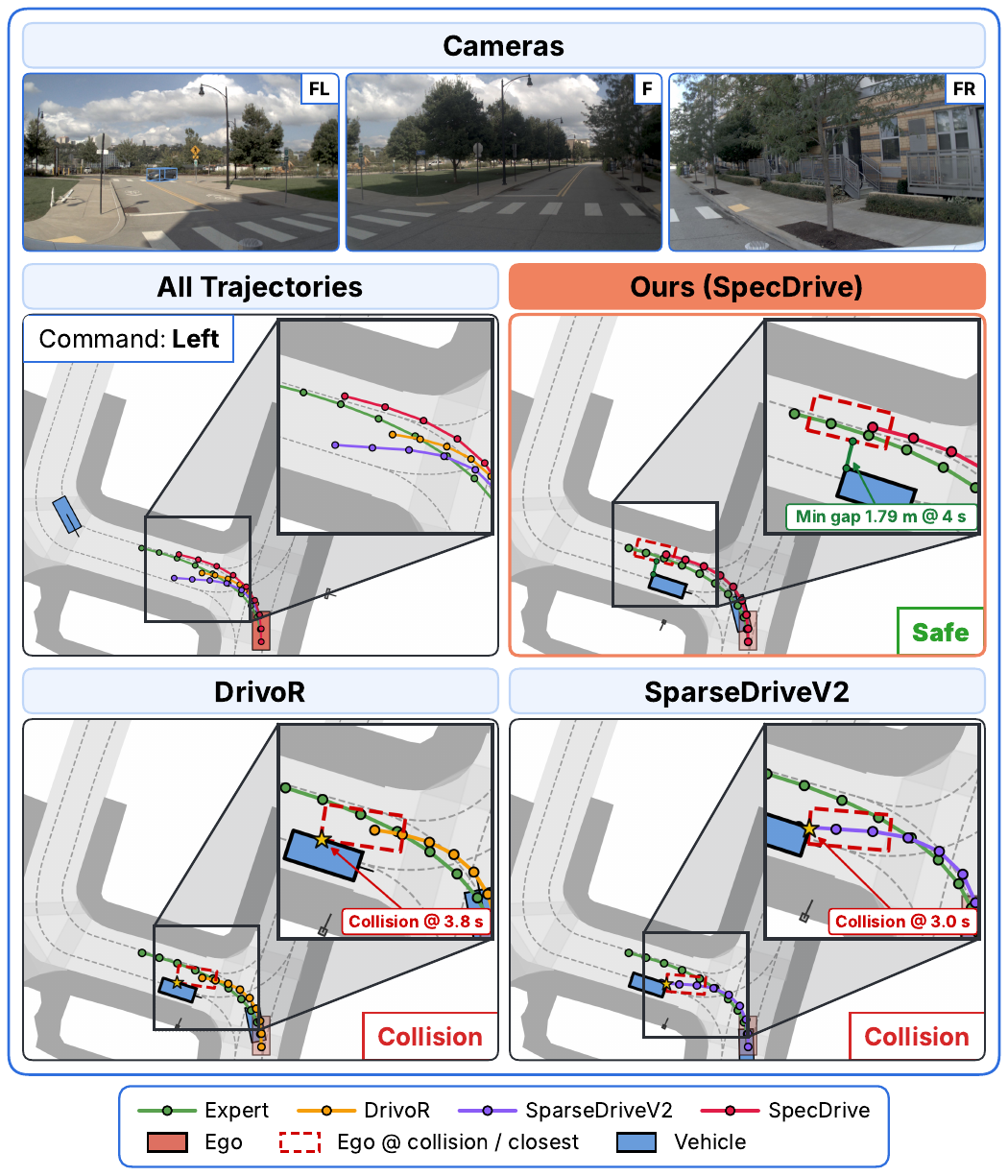}
    \caption{\textbf{Qualitative comparison with SOTA models.} Unlike DrivoR and SparseDriveV2, which collide with an oncoming vehicle, \ours achieves safe, collision-free driving.}
    \label{fig:qualitative}
    \vspace{-8pt}
\end{figure}

\paragraph{Qualitative results.}
\cref{fig:qualitative} compares planned trajectories at an urban intersection under a left-turn command, with a vehicle approaching in the opposing lane. DrivoR and SparseDriveV2 cut sharply toward that lane and collide with the vehicle at 3.8\,s and 3.0\,s, respectively, whereas \ours follows the expert's turning path and keeps at least 1.79\,m of clearance.

\begin{table}[t]
  \centering
  \caption{Comparison on NAVSIM-v2 \texttt{navhard} (ResNet-34, corrected EPDMS). Baselines are from \cite{trafficaware,vira,toad}; RAP$^\ast$ is a ResNet-34 reimplementation~\cite{vira}, and DriveSuprim is evaluated with its official checkpoint. \textbf{Bold} / \underline{underline}: best / second-best EPDMS.}
  \label{tab:navhard}
  \footnotesize
  \setlength{\tabcolsep}{2pt}
  \resizebox{\columnwidth}{!}{%
  \begin{tabular}{l*{8}{c}c}
    \toprule
    & \multicolumn{4}{c}{Stage 1} & \multicolumn{4}{c}{Stage 2} & \\
    \cmidrule(lr){2-5} \cmidrule(lr){6-9}
    \multirow{-2}{*}{Method} & NC & DAC & TTC & EP & NC & DAC & TTC & EP & \cellcolor{gray!20}{EPDMS} \\
    \midrule
    LTF~\cite{transfuser} & 96.2 & 79.5 & 95.1 & 84.1 & 77.7 & 70.2 & 75.6 & 85.1 & \cellcolor{gray!20}25.1 \\
    DiffusionDrive~\cite{diffusiondrive} & {96.8} & 86.0 & 95.8 & 84.0 & 80.1 & 72.8 & 76.6 & {85.9} & \cellcolor{gray!20}30.5 \\
    RAP$^\ast$~\cite{rap} & 89.4 & 71.8 & 89.6 & {86.6} & {90.6} & 77.6 & {88.9} & 71.4 & \cellcolor{gray!20}32.8 \\
    iPad~\cite{ipad} & 96.2 & 94.9 & 95.8 & 82.0 & 83.6 & 83.2 & 79.7 & 85.4 & \cellcolor{gray!20}34.7 \\
    DriveSuprim~\cite{drivesuprim} & 96.3 & 87.1 & {96.4} & 78.9 & 84.4 & 83.4 & 81.6 & 84.9 & \cellcolor{gray!20}\underline{36.6} \\
    \midrule
    \ours & 96.4 & {96.4} & 95.8 & 83.6 & 86.2 & {85.7} & 83.6 & 83.9 & \cellcolor{gray!20}\textbf{45.7} \\
    \bottomrule
  \end{tabular}}
\end{table}

\begin{table}[t]
  \centering
  \caption{Closed-loop results on HUGSIM~\cite{hugsim} (345 routes). All baseline results are reproduced under the same evaluation protocol. \textbf{Bold} / \underline{underline}: best / second-best HD-Score.}
  \label{tab:hugsim}
  \small
  \setlength{\tabcolsep}{3pt}
  \resizebox{\columnwidth}{!}{%
  \begin{tabular}{l|ccccc|>{\columncolor{gray!20}}c}
    \toprule
    Method & NC$\uparrow$ & DAC$\uparrow$ & TTC$\uparrow$ & COM$\uparrow$ & RC$\uparrow$ & HD-Score$\uparrow$ \\
    \midrule
    ST-P3~\cite{stp3} & 67.4 & 90.8 & 59.4 & 54.3 & 43.0 & 27.5 \\
    UniAD~\cite{uniad} & 57.0 & 79.8 & 40.7 & 47.2 & 43.5 & 21.8 \\
    VAD~\cite{vad} & 56.2 & 74.9 & 46.8 & 98.5 & 25.4 & 12.5 \\
    GenAD~\cite{genad} & 53.1 & 87.9 & 44.9 & 93.2 & 31.4 & 17.4 \\
    SSR~\cite{ssr} & 52.0 & 66.1 & 40.6 & 92.8 & 20.3 & 7.9 \\
    DrivoR~\cite{drivor} & 55.9 & 95.8 & 52.1 & 93.2 & {49.8} & 35.0 \\
    SparseDriveV2~\cite{sparsedrivev2} & 55.1 & 92.2 & 50.0 & 97.4 & 49.0 & 33.7 \\
    FPD-Drive~\cite{fpddrive} & {73.3} & {97.1} & {70.7} & 83.3 & 46.5 & \underline{37.8} \\
    \midrule
    \ours & 65.6 & {97.7} & 61.0 & 97.3 & {52.0} & \textbf{41.2} \\
    \bottomrule
  \end{tabular}%
  }
\end{table}

\subsection{Results on HUGSIM}
\label{sec:exp_hugsim}

In \Cref{tab:hugsim}, \ours obtains the best HD-Score (41.2), DAC (97.7), and RC (52.0). FPD-Drive, which distills from a planner teacher that observes future states~\cite{fpddrive}, attains higher NC and TTC (73.3 and 70.7 vs.\ 65.6 and 61.0), whereas \ours completes more of each route (RC 52.0 vs.\ 46.5) with higher comfort (COM 97.3 vs.\ 83.3), for a 3.4-point higher HD-Score.

\begin{table}[t]
  \centering
  \caption{Component and teacher ablation on NAVSIM-v2 \texttt{navtest} (ResNet-34). Top: components added cumulatively with both teachers. Bottom: the full model with a single teacher. \textbf{Bold}: best within each group.}
  \label{tab:ablation_combined}
  \footnotesize
  \setlength{\tabcolsep}{4pt}
  \begin{tabular}{l|cccc|c}
    \toprule
    Setting & NC$\uparrow$ & DAC$\uparrow$ & TTC$\uparrow$ & EP$\uparrow$ & \cellcolor{gray!20}EPDMS$\uparrow$ \\
    \midrule
    \multicolumn{6}{l}{\textit{Components (both teachers)}} \\
    Base planner & 98.5 & 96.6 & 98.0 & 85.9 & \cellcolor{gray!20}88.3 \\
    + Refiner & 98.4 & 98.6 & 97.8 & 90.7 & \cellcolor{gray!20}91.3 \\
    + Probe KD & 98.4 & 98.7 & 98.1 & 90.6 & \cellcolor{gray!20}91.4 \\
    + Grid KD & 98.6 & 98.8 & 98.1 & \textbf{91.0} & \cellcolor{gray!20}91.9 \\
    + Refiner KD (\ours) & \textbf{98.8} & \textbf{99.3} & \textbf{98.4} & 90.1 & \cellcolor{gray!20}\textbf{92.3} \\
    \midrule
    \multicolumn{6}{l}{\textit{\ours with a single teacher}} \\
    Det.\ (BEVFusion) only & \textbf{99.0} & 98.9 & \textbf{98.6} & \textbf{90.2} & \cellcolor{gray!20}\textbf{92.1} \\
    Map (ReSMap) only & 98.3 & \textbf{99.0} & 97.8 & \textbf{90.2} & \cellcolor{gray!20}91.6 \\
    \bottomrule
  \end{tabular}
\end{table}

\subsection{Ablation Studies}
\label{sec:exp_ablation}

\begin{figure}[t]
  \setlength{\fboxsep}{1pt}
  \newsavebox{\bevbox}\newlength{\bevraise}
  \newcommand{\bevpanel}[2]{\leavevmode\sbox{\bevbox}{\includegraphics[width=0.2425\linewidth]{#1}}\setlength{\bevraise}{\dimexpr\ht\bevbox-8pt\relax}\rlap{\usebox{\bevbox}}\raisebox{\bevraise}{\makebox[\wd\bevbox][l]{\hspace{1.5pt}\colorbox{black!80}{\fontsize{5}{6}\selectfont\sffamily\bfseries\color{white}#2}}}}
  \newcommand{\campanel}[2]{\leavevmode\sbox{\bevbox}{\includegraphics[width=0.3266\linewidth]{#1}}\setlength{\bevraise}{\dimexpr\ht\bevbox-8pt\relax}\rlap{\usebox{\bevbox}}\raisebox{\bevraise}{\makebox[\wd\bevbox][l]{\hspace{1.5pt}\colorbox{black!80}{\fontsize{5}{6}\selectfont\sffamily\bfseries\color{white}#2}}}}
  \begin{minipage}{\linewidth}\setlength{\parfillskip}{0pt}
    \campanel{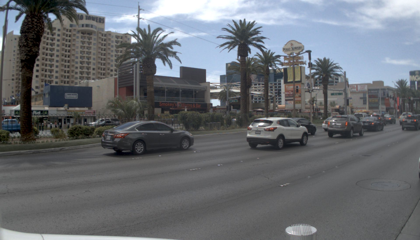}{Front left}\hfill
    \campanel{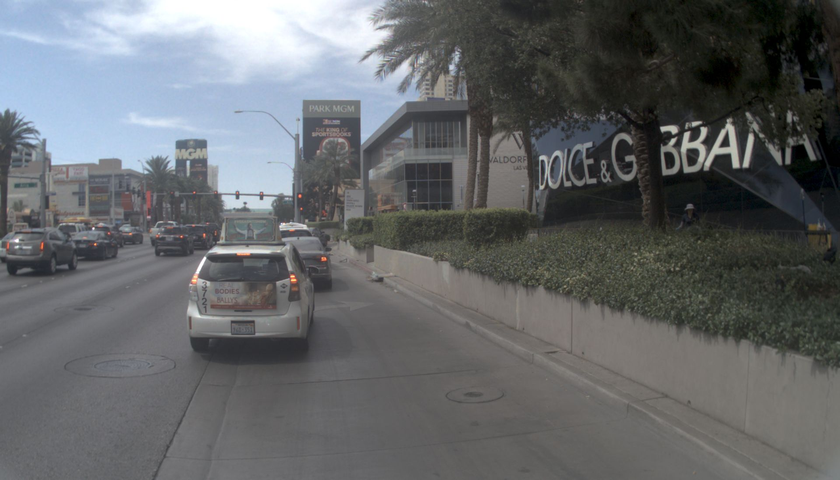}{Front}\hfill
    \campanel{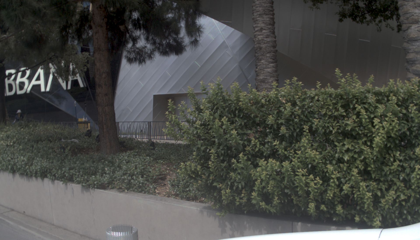}{Front right}\par\nointerlineskip\vspace{2.4pt}
    \bevpanel{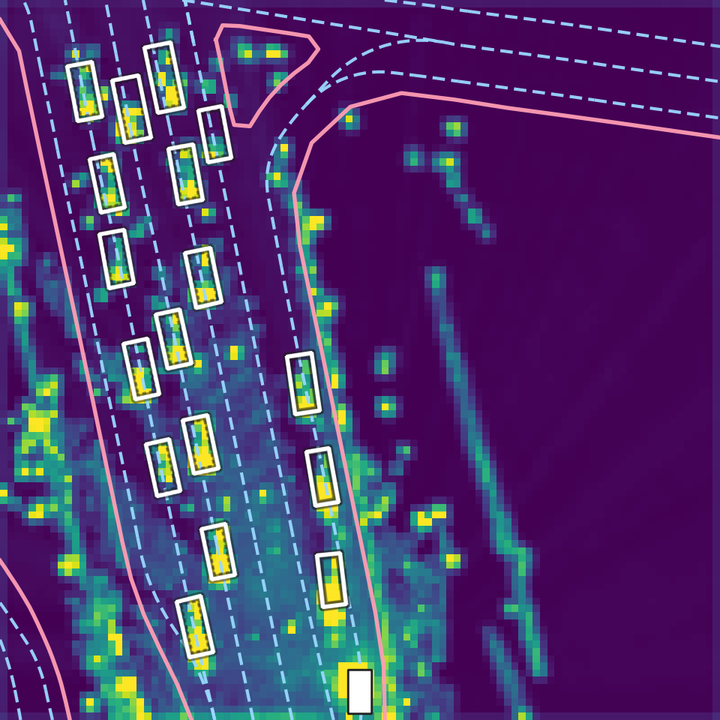}{Det. teacher}\hfill
    \bevpanel{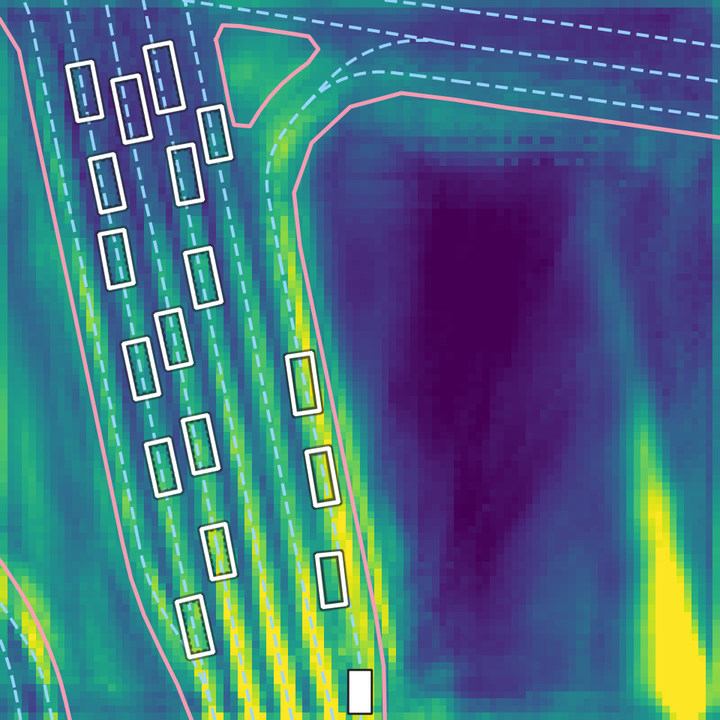}{Map teacher}\hfill
    \bevpanel{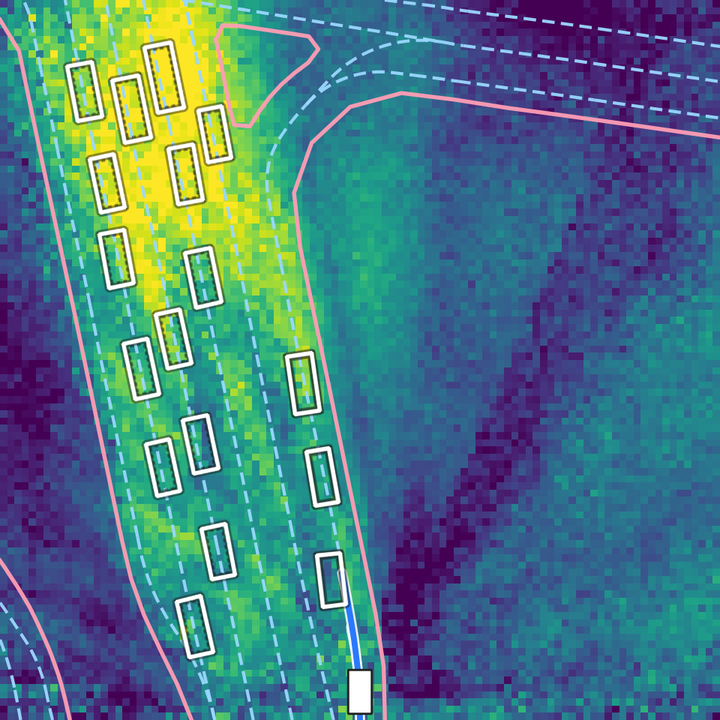}{No KD}\hfill
    \bevpanel{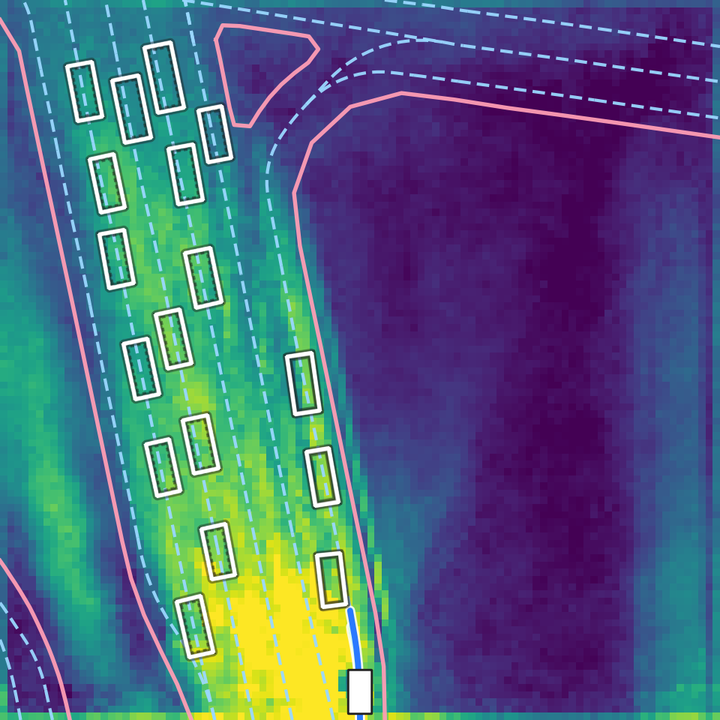}{Ours}
    \par\nointerlineskip\vspace{8pt}
    \campanel{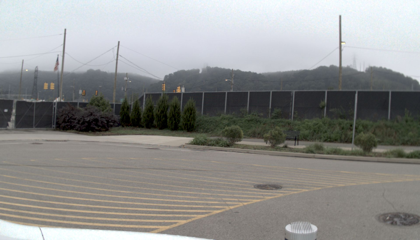}{Front left}\hfill
    \campanel{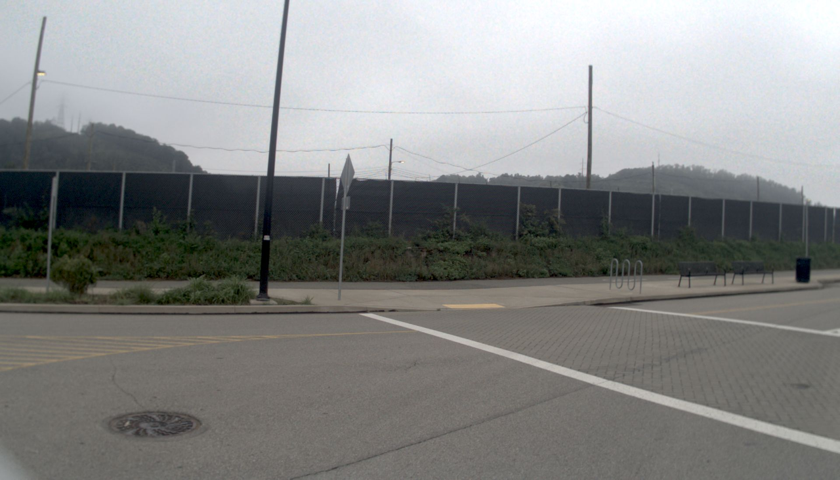}{Front}\hfill
    \campanel{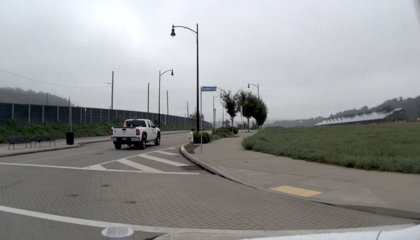}{Front right}\par\nointerlineskip\vspace{2.4pt}
    \bevpanel{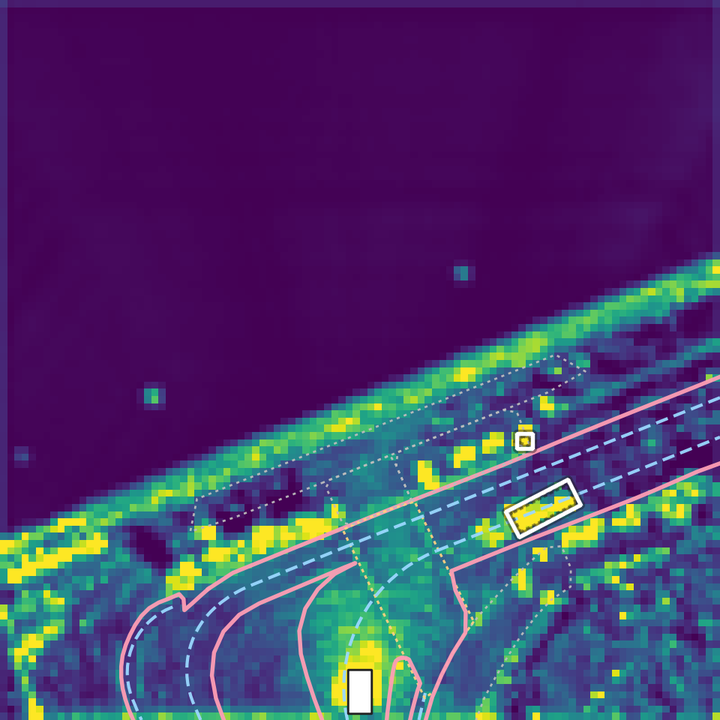}{Det. teacher}\hfill
    \bevpanel{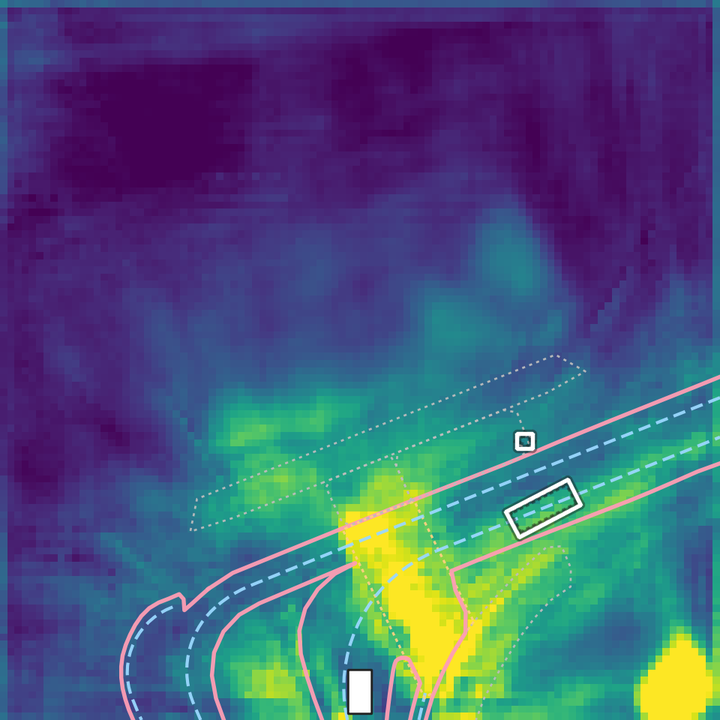}{Map teacher}\hfill
    \bevpanel{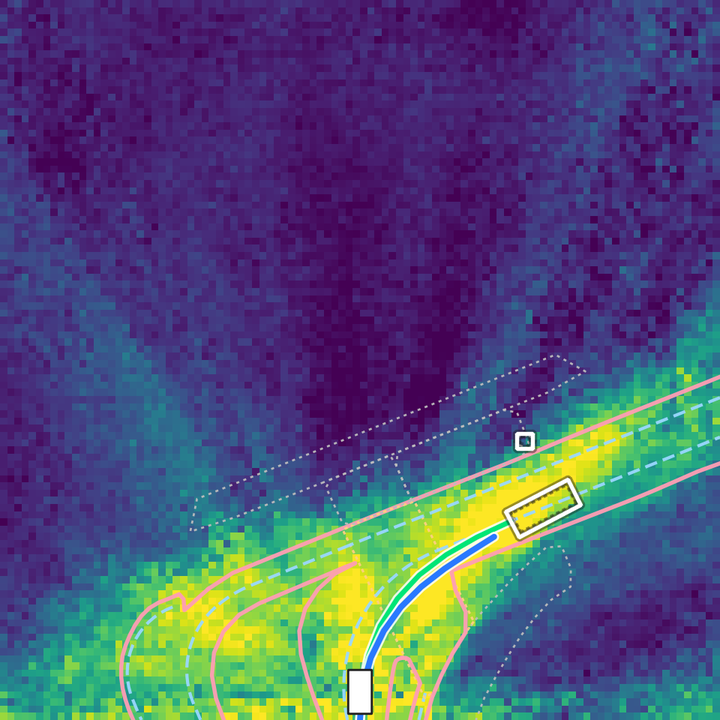}{No KD}\hfill
    \bevpanel{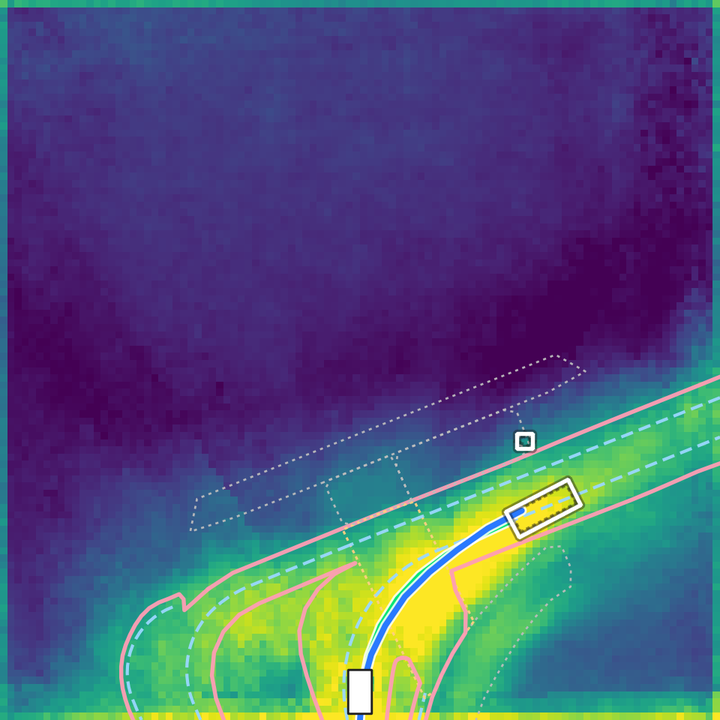}{Ours}
  \end{minipage}
  \caption{\textbf{BEV representations with camera views.} Green and blue denote the ground-truth and predicted trajectories; overlaid boxes and lines denote the detection and map ground truth. Top: only ours avoids the collision; bottom: only ours stays in the lane.}
  \label{fig:bev_viz}
\end{figure}

\paragraph{Which component contributes.}
In \Cref{tab:ablation_combined}, adding the trajectory refiner yields the largest single
gain, lifting the base planner from 88.3 to 91.3 EPDMS by scoring and refining
candidates along their paths. The refiner decides where to look, a corridor along each candidate, which mainly improves the path-dependent DAC ($+2.0$) and, through scored speed variants, EP ($+4.8$).
Adding Probe and Grid KD further raises EPDMS to 91.9.
As shown in \cref{fig:bev_viz}, the un-distilled student BEV exhibits diffuse activations
that bleed into off-road regions, whereas our distilled BEV suppresses background noise
and jointly captures the detection teacher's localized vehicle responses and the mapping
teacher's crisp lane-corridor boundaries. Refiner distillation then decides what to conclude within each corridor, passing each specialist's judgment of the hazards it perceives to the student refiner; it lifts NC, TTC, and DAC together and completes the improvement to 92.3 EPDMS.

\paragraph{Which teacher matters.}
In \Cref{tab:ablation_combined}, starting from the refiner-only baseline at 91.3 EPDMS,
adding the mapping teacher raises EPDMS to 91.6 via improved drivable-area and lane
compliance, whereas the detection teacher alone reaches 92.1 through higher collision
avoidance and time-to-collision. Using both teachers achieves the best overall score of
92.3 EPDMS, confirming their complementary roles across road-structure and object-level
hazards.

\paragraph{Do the gains require privileged teachers?}
In \Cref{tab:teacher_cam}, replacing BEVFusion and ReSMap with camera-only BEVFormer and
Mask2Map teachers under the same student and distillation setup achieves 92.1 EPDMS,
closely matching the 92.3 EPDMS of the multi-modal teachers. The distillation benefit thus
does not rely on privileged LiDAR or satellite sensors, nor on high standalone teacher accuracy;
what matters is how planning-relevant cues are selectively distilled.

\begin{table}[t]
  \centering
  \caption{Ablation studies on other teacher perception models. {Perform: accuracy of each teacher (\%), mAP for detection and mIoU for mapping.} \textbf{Bold}: best EPDMS.}
  \label{tab:teacher_cam}
  \footnotesize
  \setlength{\tabcolsep}{4pt}
  \begin{tabular}{llcc|c}
    \toprule
    Task & Teacher & Modality & Perform$\uparrow$ & \cellcolor{gray!20}EPDMS$\uparrow$ \\
    \midrule
    \begin{tabular}[c]{@{}l@{}}Detection\\Mapping\end{tabular} &
    \begin{tabular}[c]{@{}l@{}}BEVFusion~\cite{bevfusion}\\ReSMap~\cite{resmap}\end{tabular} &
    \begin{tabular}[c]{@{}c@{}}C\&L\\C\&S\end{tabular} &
    \begin{tabular}[c]{@{}c@{}}81.2\\71.6\end{tabular} &
    \cellcolor{gray!20}\textbf{92.3} \\
    \midrule
    \begin{tabular}[c]{@{}l@{}}Detection\\Mapping\end{tabular} &
    \begin{tabular}[c]{@{}l@{}}BEVFormer~\cite{bevformer}\\Mask2Map~\cite{mask2map}\end{tabular} &
    \begin{tabular}[c]{@{}c@{}}C\\C\end{tabular} &
    \begin{tabular}[c]{@{}c@{}}36.3\\47.6\end{tabular} &
    \cellcolor{gray!20}92.1 \\
    \bottomrule
  \end{tabular}
\end{table}

\section{Conclusion}
\label{sec:conclusion}

We presented \ours, an end-to-end planner trained with Selective Distillation from frozen 3D detection and online mapping specialists.
Probe-guided BEV KD selectively transfers the BEV features and anchor responses that govern candidate evaluation, while refiner KD supervises candidate scoring and correction from specialist teacher refiners built on the same frozen features.
Across NAVSIM-v1, NAVSIM-v2, and HUGSIM, \ours achieves state-of-the-art performance while ablations confirm the complementary contributions of both teachers and both distillation objectives, demonstrating the effectiveness of selective perception-to-planning transfer.

\par\vspace*{\fill}

{
    \small
    \bibliographystyle{ieeenat_fullname}
    \bibliography{main}

\begin{thebibliography}{88}
\providecommand{\natexlab}[1]{#1}
\providecommand{\url}[1]{\texttt{#1}}
\expandafter\ifx\csname urlstyle\endcsname\relax
  \providecommand{\doi}[1]{doi: #1}\else
  \providecommand{\doi}{doi: \begingroup \urlstyle{rm}\Url}\fi

\bibitem[Ang et~al.(2026)Ang, Yang, Chen, and Wang]{clover}
Sining Ang, Yuguang Yang, Canyu Chen, and Yan Wang.
\newblock Clover: Closed-loop value estimation and ranking for end-to-end
  autonomous driving planning.
\newblock \emph{arXiv preprint arXiv:2605.15120}, 2026.

\bibitem[Caesar et~al.(2020)Caesar, Bankiti, Lang, Vora, Liong, Xu, Krishnan,
  Pan, Baldan, and Beijbom]{nuscenes}
Holger Caesar, Varun Bankiti, Alex~H Lang, Sourabh Vora, Venice~Erin Liong,
  Qiang Xu, Anush Krishnan, Yu Pan, Giancarlo Baldan, and Oscar Beijbom.
\newblock nuscenes: A multimodal dataset for autonomous driving.
\newblock In \emph{2020 IEEE/CVF conference on computer vision and pattern
  recognition (CVPR)}, pages 11618--11628. IEEE, 2020.

\bibitem[Caesar et~al.(2021)Caesar, Kabzan, Tan, Fong, Wolff, Lang, Fletcher,
  Beijbom, and Omari]{nuplan}
Holger Caesar, Juraj Kabzan, Kok~Seang Tan, Whye~Kit Fong, Eric Wolff, Alex
  Lang, Luke Fletcher, Oscar Beijbom, and Sammy Omari.
\newblock nuplan: A closed-loop {ML}-based planning benchmark for autonomous
  vehicles.
\newblock In \emph{CVPR Workshops}, 2021.

\bibitem[Cao et~al.(2026)Cao, Zhang, Wei, Huang, Wang, Zhang, Jia, Mao, Wang,
  Liu, et~al.]{evodrivevla}
Jiajun Cao, Xiaoan Zhang, Xiaobao Wei, Liyuqiu Huang, Zijian Wang, Hanzhen
  Zhang, Zhengyu Jia, Wei Mao, Hao Wang, Xianming Liu, et~al.
\newblock Evodrivevla: Evolving driving vla models via collaborative
  perception-planning distillation.
\newblock \emph{arXiv preprint arXiv:2603.09465}, 2026.

\bibitem[Cao et~al.(2025)Cao, Hallgarten, Li, Dauner, Gu, Wang, Miron, Aiello,
  Li, Gilitschenski, Ivanovic, Pavone, Geiger, and Chitta]{navsimv2}
Wei Cao, Marcel Hallgarten, Tianyu Li, Daniel Dauner, Xunjiang Gu, Caojun Wang,
  Yakov Miron, Marco Aiello, Hongyang Li, Igor Gilitschenski, Boris Ivanovic,
  Marco Pavone, Andreas Geiger, and Kashyap Chitta.
\newblock Pseudo-simulation for autonomous driving.
\newblock In \emph{Conference on Robot Learning (CoRL)}, 2025.

\bibitem[Chen et~al.(2020)Chen, Zhou, Koltun, and Kr{\"a}henb{\"u}hl]{lbc}
Dian Chen, Brady Zhou, Vladlen Koltun, and Philipp Kr{\"a}henb{\"u}hl.
\newblock Learning by cheating.
\newblock In \emph{Conference on robot learning}, pages 66--75. PMLR, 2020.

\bibitem[Chen et~al.(2026)Chen, Chen, Wu, Zhang, Yang, Fu, and Ren]{fpddrive}
Li-Heng Chen, Qifeng Chen, Chengwei Wu, Yingjie Zhang, Sheng Yang, Hongbo Fu,
  and Shaoqing Ren.
\newblock Fpd-drive: Future policy distillation for end-to-end autonomous
  driving.
\newblock \emph{arXiv preprint arXiv:2610.13232}, 2026.

\bibitem[Chen et~al.(2022)Chen, Li, Zhang, Fang, Jiang, and Zhao]{bevdistill}
Zehui Chen, Zhenyu Li, Shiquan Zhang, Liangji Fang, Qinhong Jiang, and Feng
  Zhao.
\newblock Bevdistill: Cross-modal bev distillation for multi-view 3d object
  detection.
\newblock \emph{arXiv preprint arXiv:2211.09386}, 2022.

\bibitem[Chitta et~al.(2022)Chitta, Prakash, Jaeger, Yu, Renz, and
  Geiger]{transfuser}
Kashyap Chitta, Aditya Prakash, Bernhard Jaeger, Zehao Yu, Katrin Renz, and
  Andreas Geiger.
\newblock Transfuser: Imitation with transformer-based sensor fusion for
  autonomous driving.
\newblock \emph{IEEE transactions on pattern analysis and machine
  intelligence}, 45\penalty0 (11):\penalty0 12878--12895, 2022.

\bibitem[Choi et~al.(2024)Choi, Kim, Shin, and Choi]{mask2map}
Sehwan Choi, Jungho Kim, Hongjae Shin, and Jun~Won Choi.
\newblock Mask2map: Vectorized hd map construction using bird’s eye view
  segmentation masks.
\newblock In \emph{European Conference on Computer Vision}, pages 19--36.
  Springer, 2024.

\bibitem[Contributors(2023)]{openscene}
OpenScene Contributors.
\newblock Openscene: The largest up-to-date 3d occupancy prediction benchmark
  in autonomous driving.
\newblock In \emph{Proceedings of the Conference on Computer Vision and Pattern
  Recognition, Vancouver, Canada}, pages 18--22, 2023.

\bibitem[Dauner et~al.(2023)Dauner, Hallgarten, Geiger, and Chitta]{pdmclosed}
Daniel Dauner, Marcel Hallgarten, Andreas Geiger, and Kashyap Chitta.
\newblock Parting with misconceptions about learning-based vehicle motion
  planning.
\newblock In \emph{Conference on Robot Learning}, pages 1268--1281. PMLR, 2023.

\bibitem[Dauner et~al.(2024)Dauner, Hallgarten, Li, Weng, Huang, Yang, Li,
  Gilitschenski, Ivanovic, Pavone, et~al.]{navsim}
Daniel Dauner, Marcel Hallgarten, Tianyu Li, Xinshuo Weng, Zhiyu Huang, Zetong
  Yang, Hongyang Li, Igor Gilitschenski, Boris Ivanovic, Marco Pavone, et~al.
\newblock Navsim: Data-driven non-reactive autonomous vehicle simulation and
  benchmarking.
\newblock \emph{Advances in Neural Information Processing Systems},
  37:\penalty0 28706--28719, 2024.

\bibitem[Feng et~al.(2025)]{verdi}
B Feng et~al.
\newblock Verdi: Vlm-embedded reasoning for autonomous driving. arxiv preprint.
\newblock \emph{arXiv preprint arXiv:2505.15925}, 2025.

\bibitem[Feng et~al.(2024)Feng, Li, Ren, Yuan, and Wang]{plankd}
Kaituo Feng, Changsheng Li, Dongchun Ren, Ye Yuan, and Guoren Wang.
\newblock On the road to portability: Compressing end-to-end motion planner for
  autonomous driving.
\newblock In \emph{2024 IEEE/CVF Conference on Computer Vision and Pattern
  Recognition (CVPR)}, pages 15099--15108. IEEE, 2024.

\bibitem[Feng et~al.(2026)Feng, Gao, Zablocki, Li, Li, Liu, Cord, and
  Alahi]{rap}
Lan Feng, Yang Gao, Eloi Zablocki, Quanyi Li, Wuyang Li, Sichao Liu, Matthieu
  Cord, and Alexandre Alahi.
\newblock Rap: 3d rasterization augmented end-to-end planning.
\newblock In \emph{International Conference on Learning Representations}, pages
  37722--37737, 2026.

\bibitem[Guo et~al.(2026)Guo, Liu, Wu, Pan, and Lv]{ipad}
Ke Guo, Haochen Liu, Xiaojun Wu, Jia Pan, and Chen Lv.
\newblock ipad: Iterative proposal-centric end-to-end autonomous driving.
\newblock \emph{IEEE Robotics and Automation Letters}, 2026.

\bibitem[Guo et~al.(2025)Guo, Zhang, He, Wang, Jing, and Ling]{uad}
Mingzhe Guo, Zhipeng Zhang, Yuan He, Ke Wang, Liping Jing, and Haibin Ling.
\newblock End-to-end autonomous driving without costly modularization and 3d
  manual annotation.
\newblock \emph{IEEE Transactions on Pattern Analysis and Machine
  Intelligence}, 2025.

\bibitem[Guo et~al.(2021)Guo, Shi, Wang, and Li]{ligastereo}
Xiaoyang Guo, Shaoshuai Shi, Xiaogang Wang, and Hongsheng Li.
\newblock Liga-stereo: Learning lidar geometry aware representations for
  stereo-based 3d detector.
\newblock In \emph{2021 IEEE/CVF International Conference on Computer Vision
  (ICCV)}, pages 3133--3143. IEEE, 2021.

\bibitem[Hao et~al.(2024)Hao, Li, Zhang, Li, Yin, Jung, Park, Yoo, Zhao, and
  Zhang]{mapdistill}
Xiaoshuai Hao, Ruikai Li, Hui Zhang, Dingzhe Li, Rong Yin, Sangil Jung,
  Seung-In Park, ByungIn Yoo, Haimei Zhao, and Jing Zhang.
\newblock Mapdistill: Boosting efficient camera-based hd map construction via
  camera-lidar fusion model distillation.
\newblock In \emph{European Conference on Computer Vision}, pages 166--183.
  Springer, 2024.

\bibitem[He et~al.(2026)He, Hu, Su, Zhang, Liu, Li, Tian, Shen, Li, Li, Yang,
  Huang, Zhang, Chen, Zhang, Dai, Dai, Liu, Huang, and Wang]{drivezero}
Hao He, Chengcheng Hu, Zirun Su, Heng Zhang, Haisong Liu, Jinke Li, Haochen
  Tian, Zhenwei Shen, Hongyang Li, Zhichao Li, Yunchen Yang, Bochao Huang, Siyu
  Zhang, Kuangye Chen, Xiongjie Zhang, Wentao Dai, Hengchen Dai, Siyuan Liu,
  Zehao Huang, and Naiyan Wang.
\newblock Drivezero: End-to-end driving beyond human demonstrations.
\newblock \emph{arXiv preprint arXiv:2609.06055}, 2026.

\bibitem[Hegde et~al.(2025)Hegde, Yasarla, Cai, Han, Bhattacharyya, Mahajan,
  Liu, Garrepalli, Patel, and Porikli]{dima}
Deepti Hegde, Rajeev Yasarla, Hong Cai, Shizhong Han, Apratim Bhattacharyya,
  Shweta Mahajan, Litian Liu, Risheek Garrepalli, Vishal~M Patel, and Fatih
  Porikli.
\newblock Distilling multi-modal large language models for autonomous driving.
\newblock In \emph{2025 IEEE/CVF Conference on Computer Vision and Pattern
  Recognition (CVPR)}, pages 27575--27585. IEEE, 2025.

\bibitem[Hinton et~al.(2015)Hinton, Vinyals, and Dean]{hinton}
Geoffrey Hinton, Oriol Vinyals, and Jeff Dean.
\newblock Distilling the knowledge in a neural network.
\newblock \emph{arXiv preprint arXiv:1503.02531}, 2015.

\bibitem[Hong et~al.(2026)Hong, Zhou, Li, Zhou, Liu, Luo, Xu, Yang, and
  Song]{drivefuture}
Yufeng Hong, Xiaotian Zhou, Yingyan Li, Xiangpo Zhou, Lin Liu, Yadan Luo,
  Shaoqing Xu, Lei Yang, and Ziying Song.
\newblock Drivefuture: Future-aware latent world models for autonomous driving.
\newblock \emph{arXiv preprint arXiv:2605.09701}, 2026.

\bibitem[Hou et~al.(2019)Hou, Ma, Liu, and Loy]{fmnet}
Yuenan Hou, Zheng Ma, Chunxiao Liu, and Chen~Change Loy.
\newblock Learning to steer by mimicking features from heterogeneous auxiliary
  networks.
\newblock In \emph{Proceedings of the AAAI Conference on Artificial
  Intelligence}, pages 8433--8440, 2019.

\bibitem[Hu et~al.(2022)Hu, Chen, Wu, Li, Yan, and Tao]{stp3}
Shengchao Hu, Li Chen, Penghao Wu, Hongyang Li, Junchi Yan, and Dacheng Tao.
\newblock St-p3: End-to-end vision-based autonomous driving via
  spatial-temporal feature learning.
\newblock In \emph{European Conference on Computer Vision}, pages 533--549.
  Springer, 2022.

\bibitem[Hu et~al.(2023)Hu, Yang, Chen, Li, Sima, Zhu, Chai, Du, Lin, Wang,
  et~al.]{uniad}
Yihan Hu, Jiazhi Yang, Li Chen, Keyu Li, Chonghao Sima, Xizhou Zhu, Siqi Chai,
  Senyao Du, Tianwei Lin, Wenhai Wang, et~al.
\newblock Planning-oriented autonomous driving.
\newblock In \emph{2023 IEEE/CVF Conference on Computer Vision and Pattern
  Recognition (CVPR)}, pages 17853--17862. IEEE, 2023.

\bibitem[Jia et~al.(2023{\natexlab{a}})Jia, Gao, Chen, Yan, Liu, and
  Li]{driveadapter}
Xiaosong Jia, Yulu Gao, Li Chen, Junchi Yan, Patrick~Langechuan Liu, and
  Hongyang Li.
\newblock Driveadapter: Breaking the coupling barrier of perception and
  planning in end-to-end autonomous driving.
\newblock In \emph{2023 IEEE/CVF International Conference on Computer Vision
  (ICCV)}, pages 7919--7929. IEEE, 2023{\natexlab{a}}.

\bibitem[Jia et~al.(2023{\natexlab{b}})Jia, Wu, Chen, Xie, He, Yan, and
  Li]{thinktwice}
Xiaosong Jia, Penghao Wu, Li Chen, Jiangwei Xie, Conghui He, Junchi Yan, and
  Hongyang Li.
\newblock Think twice before driving: Towards scalable decoders for end-to-end
  autonomous driving.
\newblock In \emph{CVPR}, 2023{\natexlab{b}}.

\bibitem[Jia et~al.(2025)Jia, You, Zhang, and Yan]{drivetransformer}
Xiaosong Jia, Junqi You, Zhiyuan Zhang, and Junchi Yan.
\newblock Drivetransformer: Unified transformer for scalable end-to-end
  autonomous driving.
\newblock In \emph{International Conference on Learning Representations}, pages
  67227--67243, 2025.

\bibitem[Jiang et~al.(2023)Jiang, Chen, Xu, Liao, Chen, Zhou, Zhang, Liu,
  Huang, and Wang]{vad}
Bo Jiang, Shaoyu Chen, Qing Xu, Bencheng Liao, Jiajie Chen, Helong Zhou, Qian
  Zhang, Wenyu Liu, Chang Huang, and Xinggang Wang.
\newblock Vad: Vectorized scene representation for efficient autonomous
  driving.
\newblock In \emph{2023 IEEE/CVF International Conference on Computer Vision
  (ICCV)}, pages 8306--8316. IEEE, 2023.

\bibitem[Jiang et~al.(2026)Jiang, Chen, Gao, Liao, Zhang, Liu, and Wang]{vadv2}
Bo Jiang, Shaoyu Chen, Hao Gao, Bencheng Liao, Qian Zhang, Wenyu Liu, and
  Xinggang Wang.
\newblock Vadv2: End-to-end vectorized autonomous driving via probabilistic
  planning.
\newblock In \emph{International Conference on Learning Representations}, pages
  68886--68900, 2026.

\bibitem[Khan and Gauch(2025)]{tinybev}
Reeshad Khan and John Gauch.
\newblock Tinybev: Cross-modal knowledge distillation for efficient multi-task
  bird's-eye-view perception and planning.
\newblock In \emph{2025 IEEE/CVF International Conference on Computer Vision
  Workshops (ICCVW)}, pages 4636--4644. IEEE, 2025.

\bibitem[Kim et~al.(2026{\natexlab{a}})Kim, Oh, Yu, Shin, Kwak, and
  Choi]{safedrive}
Jungho Kim, Jiyong Oh, Seunghoon Yu, Hongjae Shin, Donghyuk Kwak, and Jun~Won
  Choi.
\newblock Safedrive: Fine-grained safety reasoning for end-to-end driving in a
  sparse world.
\newblock \emph{arXiv preprint arXiv:2602.18887}, 2026{\natexlab{a}}.

\bibitem[Kim et~al.(2026{\natexlab{b}})Kim, Lee, Jeong, Lim, Park, and
  Hwang]{resmap}
Kyungmin Kim, Sumin Lee, Sungoh Jeong, DoHyun Lim, Seonghyun Park, and Soonmin
  Hwang.
\newblock Resmap: Recasting satellite priors for robust and accurate online hd
  map construction.
\newblock In \emph{Advances in Neural Information Processing Systems
  (NeurIPS)}, 2026{\natexlab{b}}.

\bibitem[Kirby et~al.(2026)Kirby, Boulch, Xu, Yin, Puy, Zablocki, Bursuc,
  Gidaris, Marlet, Bartoccioni, et~al.]{drivor}
Ellington Kirby, Alexandre Boulch, Yihong Xu, Yuan Yin, Gilles Puy, {\'E}loi
  Zablocki, Andrei Bursuc, Spyros Gidaris, Renaud Marlet, Florent Bartoccioni,
  et~al.
\newblock Driving on registers.
\newblock In \emph{Proceedings of the IEEE/CVF Conference on Computer Vision
  and Pattern Recognition}, pages 32058--32069, 2026.

\bibitem[Klingner et~al.(2023)Klingner, Borse, Kumar, Rezaei, Narayanan,
  Yogamani, and Porikli]{x3kd}
Marvin Klingner, Shubhankar Borse, Varun~Ravi Kumar, Behnaz Rezaei, Venkatraman
  Narayanan, Senthil Yogamani, and Fatih Porikli.
\newblock X 3 kd: Knowledge distillation across modalities, tasks and stages
  for multi-camera 3d object detection.
\newblock In \emph{2023 IEEE/CVF Conference on Computer Vision and Pattern
  Recognition (CVPR)}, pages 13343--13353. IEEE, 2023.

\bibitem[Kwon et~al.(2025)Kwon, Yoon, Son, and Kwak]{memdistill}
Donghyeon Kwon, Youngseok Yoon, Hyeongseok Son, and Suha Kwak.
\newblock Memdistill: Distilling lidar knowledge into memory for camera-only 3d
  object detection.
\newblock In \emph{2025 IEEE/CVF International Conference on Computer Vision
  (ICCV)}, pages 6828--6838. IEEE, 2025.

\bibitem[Li et~al.(2025{\natexlab{a}})Li, Li, Lan, Xie, Zhang, Liu, Wu, Yu, and
  Alvarez]{hydramdppp}
Kailin Li, Zhenxin Li, Shiyi Lan, Yuan Xie, Zhizhong Zhang, Jiayi Liu, Zuxuan
  Wu, Zhiding Yu, and Jose~M Alvarez.
\newblock Hydra-mdp++: Advancing end-to-end driving via expert-guided
  hydra-distillation.
\newblock \emph{arXiv preprint arXiv:2503.12820}, 2025{\natexlab{a}}.

\bibitem[Li and Cui(2025)]{ssr}
Peidong Li and Dixiao Cui.
\newblock Navigation-guided sparse scene representation for end-to-end
  autonomous driving.
\newblock In \emph{International Conference on Learning Representations}, pages
  29118--29134, 2025.

\bibitem[Li and Bilen(2020)]{kd4mtl}
Wei-Hong Li and Hakan Bilen.
\newblock Knowledge distillation for multi-task learning.
\newblock In \emph{European Conference on Computer Vision}, pages 163--176.
  Springer, 2020.

\bibitem[Li et~al.(2024{\natexlab{a}})Li, Liu, and Bilen]{universalrep}
Wei-Hong Li, Xialei Liu, and Hakan Bilen.
\newblock Universal representations: A unified look at multiple task and domain
  learning.
\newblock \emph{International Journal of Computer Vision}, 132\penalty0
  (5):\penalty0 1521--1545, 2024{\natexlab{a}}.

\bibitem[Li et~al.(2025{\natexlab{b}})Li, Fan, He, Wang, Chen, Zhang, and
  Tan]{law}
Yingyan Li, Lue Fan, Jiawei He, Yuqi Wang, Yuntao Chen, Zhaoxiang Zhang, and
  Tieniu Tan.
\newblock Enhancing end-to-end autonomous driving with latent world model.
\newblock In \emph{International Conference on Learning Representations}, pages
  42942--42959, 2025{\natexlab{b}}.

\bibitem[Li et~al.(2025{\natexlab{c}})Li, Wang, Liu, He, Fan, and Zhang]{wote}
Yingyan Li, Yuqi Wang, Yang Liu, Jiawei He, Lue Fan, and Zhaoxiang Zhang.
\newblock End-to-end driving with online trajectory evaluation via bev world
  model.
\newblock In \emph{2025 IEEE/CVF International Conference on Computer Vision
  (ICCV)}, pages 27137--27146. IEEE, 2025{\natexlab{c}}.

\bibitem[Li et~al.(2024{\natexlab{b}})Li, Li, Wang, Lan, Yu, Ji, Li, Zhu,
  Kautz, Wu, et~al.]{hydramdp}
Zhenxin Li, Kailin Li, Shihao Wang, Shiyi Lan, Zhiding Yu, Yishen Ji, Zhiqi Li,
  Ziyue Zhu, Jan Kautz, Zuxuan Wu, et~al.
\newblock Hydra-mdp: End-to-end multimodal planning with multi-target
  hydra-distillation.
\newblock \emph{arXiv preprint arXiv:2406.06978}, 2024{\natexlab{b}}.

\bibitem[Li et~al.(2024{\natexlab{c}})Li, Wang, Li, Xie, Sima, Lu, Yu, and
  Dai]{bevformer}
Zhiqi Li, Wenhai Wang, Hongyang Li, Enze Xie, Chonghao Sima, Tong Lu, Qiao Yu,
  and Jifeng Dai.
\newblock Bevformer: learning bird’s-eye-view representation from
  lidar-camera via spatiotemporal transformers.
\newblock \emph{IEEE Transactions on Pattern Analysis and Machine
  Intelligence}, 47\penalty0 (3):\penalty0 2020--2036, 2024{\natexlab{c}}.

\bibitem[Li et~al.(2025{\natexlab{d}})Li, Yao, Wang, Sun, Chen, Chang, Shen,
  Wu, Lan, and Alvarez]{gtrs}
Zhenxin Li, Wenhao Yao, Zi Wang, Xinglong Sun, Joshua Chen, Nadine Chang,
  Maying Shen, Zuxuan Wu, Shiyi Lan, and Jose~M Alvarez.
\newblock Generalized trajectory scoring for end-to-end multimodal planning.
\newblock \emph{arXiv preprint arXiv:2506.06664}, 2025{\natexlab{d}}.

\bibitem[Liao et~al.(2025)Liao, Chen, Yin, Jiang, Wang, Yan, Zhang, Li, Zhang,
  Zhang, et~al.]{diffusiondrive}
Bencheng Liao, Shaoyu Chen, Haoran Yin, Bo Jiang, Cheng Wang, Sixu Yan, Xinbang
  Zhang, Xiangyu Li, Ying Zhang, Qian Zhang, et~al.
\newblock Diffusiondrive: Truncated diffusion model for end-to-end autonomous
  driving.
\newblock In \emph{2025 IEEE/CVF Conference on Computer Vision and Pattern
  Recognition (CVPR)}, pages 12037--12047. IEEE, 2025.

\bibitem[Liao et~al.(2022)Liao, Xie, and Geiger]{kitti360}
Yiyi Liao, Jun Xie, and Andreas Geiger.
\newblock Kitti-360: A novel dataset and benchmarks for urban scene
  understanding in 2d and 3d.
\newblock \emph{IEEE Transactions on Pattern Analysis and Machine
  Intelligence}, 45\penalty0 (3):\penalty0 3292--3310, 2022.

\bibitem[Liu et~al.(2026{\natexlab{a}})Liu, Jia, Yu, Song, Li, Jia, Wu, Hao,
  and Luo]{guideflow}
Lin Liu, Caiyan Jia, Guanyi Yu, Ziying Song, JunQiao Li, Feiyang Jia, Peiliang
  Wu, Xiaoshuai Hao, and Yadan Luo.
\newblock Guideflow: Constraint-guided flow matching for planning in end-to-end
  autonomous driving.
\newblock In \emph{Proceedings of the IEEE/CVF Conference on Computer Vision
  and Pattern Recognition}, pages 3719--3728, 2026{\natexlab{a}}.

\bibitem[Liu et~al.(2026{\natexlab{b}})Liu, Lv, Wang, Fan, Zhao, Zheng, Zhong,
  Xie, Zhao, Liao, et~al.]{perceptdrive}
Yushan Liu, Tianxiong Lv, Bohua Wang, Hangqi Fan, Chenxu Zhao, He Zheng,
  Xuchang Zhong, Yifan Xie, Congyang Zhao, Zhihao Liao, et~al.
\newblock Perceptdrive: Perception prior world-action modeling with adaptive
  expert routing for end-to-end autonomous driving.
\newblock \emph{arXiv preprint arXiv:2607.20175}, 2026{\natexlab{b}}.

\bibitem[Liu et~al.(2023)Liu, Tang, Amini, Yang, Mao, Rus, and Han]{bevfusion}
Zhijian Liu, Haotian Tang, Alexander Amini, Xinyu Yang, Huizi Mao, Daniela~L
  Rus, and Song Han.
\newblock Bevfusion: Multi-task multi-sensor fusion with unified bird's-eye
  view representation.
\newblock In \emph{2023 IEEE international conference on robotics and
  automation (ICRA)}, pages 2774--2781. ieee, 2023.

\bibitem[Oquab et~al.(2023)Oquab, Darcet, Moutakanni, Vo, Szafraniec, Khalidov,
  Fernandez, Haziza, Massa, El-Nouby, et~al.]{dinov2}
Maxime Oquab, Timoth{\'e}e Darcet, Th{\'e}o Moutakanni, Huy Vo, Marc
  Szafraniec, Vasil Khalidov, Pierre Fernandez, Daniel Haziza, Francisco Massa,
  Alaaeldin El-Nouby, et~al.
\newblock Dinov2: Learning robust visual features without supervision.
\newblock \emph{arXiv preprint arXiv:2304.07193}, 2023.

\bibitem[Philion et~al.(2020)Philion, Kar, and Fidler]{pkl}
Jonah Philion, Amlan Kar, and Sanja Fidler.
\newblock Learning to evaluate perception models using planner-centric metrics.
\newblock In \emph{2020 IEEE/CVF Conference on Computer Vision and Pattern
  Recognition (CVPR)}, pages 14052--14061. IEEE, 2020.

\bibitem[Romero et~al.(2015)Romero, Ballas, Kahou, Chassang, Gatta, and
  Bengio]{fitnets}
Adriana Romero, Nicolas Ballas, Samira~Ebrahimi Kahou, Antoine Chassang, Carlo
  Gatta, and Yoshua Bengio.
\newblock Fitnets: Hints for thin deep nets.
\newblock In \emph{International Conference on Learning Representations
  (ICLR)}, 2015.

\bibitem[Song et~al.(2026)Song, Liu, Pan, Liao, Guo, Yang, Zhang, Xu, Jia, and
  Luo]{diver}
Ziying Song, Lin Liu, Hongyu Pan, Bencheng Liao, Mingzhe Guo, Lei Yang,
  Yongchang Zhang, Shaoqing Xu, Caiyan Jia, and Yadan Luo.
\newblock Diver: Reinforced diffusion breaks imitation bottlenecks in
  end-to-end autonomous driving.
\newblock \emph{IEEE Transactions on Pattern Analysis and Machine
  Intelligence}, 2026.

\bibitem[Sun et~al.(2020)Sun, Kretzschmar, Dotiwalla, Chouard, Patnaik, Tsui,
  Guo, Zhou, Chai, Caine, et~al.]{waymo}
Pei Sun, Henrik Kretzschmar, Xerxes Dotiwalla, Aurelien Chouard, Vijaysai
  Patnaik, Paul Tsui, James Guo, Yin Zhou, Yuning Chai, Benjamin Caine, et~al.
\newblock Scalability in perception for autonomous driving: Waymo open dataset.
\newblock In \emph{2020 IEEE/CVF Conference on Computer Vision and Pattern
  Recognition (CVPR)}, pages 2443--2451. IEEE, 2020.

\bibitem[Sun et~al.(2025)Sun, Lin, Shi, Zhang, Wu, and Zheng]{sparsedrive}
Wenchao Sun, Xuewu Lin, Yining Shi, Chuang Zhang, Haoran Wu, and Sifa Zheng.
\newblock Sparsedrive: End-to-end autonomous driving via sparse scene
  representation.
\newblock In \emph{2025 IEEE International Conference on Robotics and
  Automation (ICRA)}, pages 8795--8801. IEEE, 2025.

\bibitem[Sun et~al.(2026)Sun, Lin, Chen, Pei, Li, Shi, and
  Zheng]{sparsedrivev2}
Wenchao Sun, Xuewu Lin, Keyu Chen, Zixiang Pei, Xiang Li, Yining Shi, and Sifa
  Zheng.
\newblock Sparsedrivev2: Scoring is all you need for end-to-end autonomous
  driving.
\newblock In \emph{European Conference on Computer Vision}, pages 446--463.
  Springer, 2026.

\bibitem[Tian et~al.(2026)Tian, Li, Liu, Yang, Qiu, Li, Wang, Gao, Zhang, Wang,
  Ye, Tan, Chen, and Li]{simscale}
Haochen Tian, Tianyu Li, Haochen Liu, Jiazhi Yang, Yihang Qiu, Guang Li, Junli
  Wang, Yinfeng Gao, Zhang Zhang, Liang Wang, Hangjun Ye, Tieniu Tan, Long
  Chen, and Hongyang Li.
\newblock Simscale: Learning to drive via real-world simulation at scale.
\newblock In \emph{Proceedings of the IEEE/CVF Conference on Computer Vision
  and Pattern Recognition (CVPR)}, 2026.

\bibitem[Wang et~al.(2026{\natexlab{a}})Wang, Zheng, Liu, Xing, Li, Ma, Ye,
  Chen, Li, Chen, et~al.]{meanfuser}
Junli Wang, Yinan Zheng, Xueyi Liu, Zebin Xing, Pengfei Li, Kun Ma, Hangjun Ye,
  Guang Chen, Guang Li, Long Chen, et~al.
\newblock Meanfuser: Fast one-step multi-modal trajectory generation and
  adaptive reconstruction via meanflow for end-to-end autonomous driving.
\newblock In \emph{Proceedings of the IEEE/CVF Conference on Computer Vision
  and Pattern Recognition}, pages 17884--17893, 2026{\natexlab{a}}.

\bibitem[Wang et~al.(2026{\natexlab{b}})Wang, Yang, Bai, Zhang, Liu, Zheng,
  Long, Lu, and Lu]{drivejepa}
Linhan Wang, Zichong Yang, Chen Bai, Guoxiang Zhang, Xiaotong Liu, Xiaoyin
  Zheng, Xiao-Xiao Long, Chang-Tien Lu, and Cheng Lu.
\newblock Drive-jepa: Video jepa meets multimodal trajectory distillation for
  end-to-end driving.
\newblock \emph{arXiv preprint arXiv:2601.22032}, 2026{\natexlab{b}}.

\bibitem[Wang et~al.(2019)Wang, Yuan, Zhang, and Feng]{distilling}
Tao Wang, Li Yuan, Xiaopeng Zhang, and Jiashi Feng.
\newblock Distilling object detectors with fine-grained feature imitation.
\newblock In \emph{2019 IEEE/CVF conference on computer vision and pattern
  recognition (CVPR)}, pages 4928--4937. IEEE, 2019.

\bibitem[Wang et~al.(2026{\natexlab{c}})Wang, Xiang, Zhou, Wang, Huang, Huang,
  Wei, Zhou, Wang, Chen, et~al.]{wajepa}
Xinlin Wang, Yujiao Xiang, Yuheng Zhou, Jingqi Wang, Minqing Huang, Jiajie
  Huang, Dongxu Wei, Tingguang Zhou, Xiyang Wang, Gong Chen, et~al.
\newblock Wa-jepa: Rethinking the video jepa paradigm for world-action modeling
  in autonomous driving.
\newblock \emph{arXiv preprint arXiv:2608.20974}, 2026{\natexlab{c}}.

\bibitem[Wang et~al.(2023)Wang, Li, Luo, Xie, and Yang]{distillbev}
Zeyu Wang, Dingwen Li, Chenxu Luo, Cihang Xie, and Xiaodong Yang.
\newblock Distillbev: Boosting multi-camera 3d object detection with
  cross-modal knowledge distillation.
\newblock In \emph{2023 IEEE/CVF International Conference on Computer Vision
  (ICCV)}, pages 8603--8612. IEEE, 2023.

\bibitem[Wei et~al.(2021)Wei, Ren, Zeng, Liang, Yang, and Urtasun]{perceive}
Bob Wei, Mengye Ren, Wenyuan Zeng, Ming Liang, Bin Yang, and Raquel Urtasun.
\newblock Perceive, attend, and drive: Learning spatial attention for safe
  self-driving.
\newblock In \emph{2021 IEEE International Conference on Robotics and
  Automation (ICRA)}, pages 4875--4881. IEEE, 2021.

\bibitem[Wozniak et~al.(2026)Wozniak, Liu, Cai, and Jensfelt]{prix}
Maciej Wozniak, Lianhang Liu, Yixi Cai, and Patric Jensfelt.
\newblock Prix: Learning to plan from raw pixels for end-to-end autonomous
  driving.
\newblock \emph{IEEE Robotics and Automation Letters}, 11\penalty0
  (5):\penalty0 6400--6407, 2026.

\bibitem[Wu et~al.(2022)Wu, Jia, Chen, Yan, Li, and Qiao]{tcp}
Penghao Wu, Xiaosong Jia, Li Chen, Junchi Yan, Hongyang Li, and Yu Qiao.
\newblock Trajectory-guided control prediction for end-to-end autonomous
  driving: A simple yet strong baseline.
\newblock \emph{Advances in Neural Information Processing Systems},
  35:\penalty0 6119--6132, 2022.

\bibitem[Xiao et~al.(2021)Xiao, Shao, Hao, Zhang, Chai, Jiao, Li, Wu, Sun,
  Jiang, et~al.]{pandaset}
Pengchuan Xiao, Zhenlei Shao, Steven Hao, Zishuo Zhang, Xiaolin Chai, Judy
  Jiao, Zesong Li, Jian Wu, Kai Sun, Kun Jiang, et~al.
\newblock Pandaset: Advanced sensor suite dataset for autonomous driving.
\newblock In \emph{2021 IEEE international intelligent transportation systems
  conference (ITSC)}, pages 3095--3101. IEEE, 2021.

\bibitem[Xu et~al.(2024)Xu, Hu, Zhang, Meyer, Mustikovela, Srinivasa, Wolff,
  and Huang]{vlmad}
Yi Xu, Yuxin Hu, Zaiwei Zhang, Gregory~P Meyer, Siva~Karthik Mustikovela,
  Siddhartha Srinivasa, Eric~M Wolff, and Xin Huang.
\newblock Vlm-ad: End-to-end autonomous driving through vision-language model
  supervision.
\newblock \emph{arXiv preprint arXiv:2412.14446}, 2024.

\bibitem[Xu et~al.(2026)Xu, Zablocki, Yin, Ramzi, Kirby, Boulch, and
  Cord]{toad}
Yihong Xu, Eloi Zablocki, Yuan Yin, Elias Ramzi, Ellington Kirby, Alexandre
  Boulch, and Matthieu Cord.
\newblock Test-time trajectory optimization for autonomous driving.
\newblock \emph{arXiv preprint arXiv:2606.07170}, 2026.

\bibitem[Yan et~al.(2025)Yan, Li, Cui, Li, Jiang, Ren, Li, Li, Wen, and
  Yu]{mapkd}
Ziyang Yan, Ruikai Li, Zhiyong Cui, Bohan Li, Han Jiang, Yilong Ren, Aoyong Li,
  Zhenning Li, Sijia Wen, and Haiyang Yu.
\newblock Mapkd: Unlocking prior knowledge with cross-modal distillation for
  efficient online hd map construction.
\newblock \emph{arXiv preprint arXiv:2508.15653}, 2025.

\bibitem[Yao et~al.(2026)Yao, Li, Lan, Wang, Sun, Alvarez, and Wu]{drivesuprim}
Wenhao Yao, Zhenxin Li, Shiyi Lan, Zi Wang, Xinglong Sun, Jose~M Alvarez, and
  Zuxuan Wu.
\newblock Drivesuprim: Towards precise trajectory selection for end-to-end
  planning.
\newblock In \emph{Proceedings of the AAAI Conference on Artificial
  Intelligence}, pages 11910--11918, 2026.

\bibitem[Yu et~al.(2025)Yu, Zhang, Zhao, Yan, and Wang]{distilldrive}
Rui Yu, Xianghang Zhang, Runkai Zhao, Huaicheng Yan, and Meng Wang.
\newblock Distilldrive: End-to-end multi-mode autonomous driving distillation
  by isomorphic hetero-source planning model.
\newblock In \emph{2025 IEEE/CVF International Conference on Computer Vision
  (ICCV)}, pages 26188--26197. IEEE, 2025.

\bibitem[Zhang et~al.(2026{\natexlab{a}})Zhang, Li, Song, and
  Zhang]{perception}
Bozhou Zhang, Jingyu Li, Nan Song, and Li Zhang.
\newblock Perception in plan: Coupled perception and planning for end-to-end
  autonomous driving.
\newblock In \emph{Proceedings of the AAAI Conference on Artificial
  Intelligence}, pages 12376--12384, 2026{\natexlab{a}}.

\bibitem[Zhang et~al.(2026{\natexlab{b}})Zhang, Li, and Li]{idol}
Chenghao Zhang, Timin Li, and Dongmei Li.
\newblock Idol: Inverse-dynamics-guided future prediction for end-to-end
  autonomous driving.
\newblock \emph{arXiv preprint arXiv:2605.31476}, 2026{\natexlab{b}}.

\bibitem[Zhang et~al.(2023)Zhang, Huang, and Ohn-Bar]{cat}
Jimuyang Zhang, Zanming Huang, and Eshed Ohn-Bar.
\newblock Coaching a teachable student.
\newblock In \emph{2023 IEEE/CVF Conference on Computer Vision and Pattern
  Recognition (CVPR)}, pages 7805--7815, 2023.

\bibitem[Zhang et~al.(2021)Zhang, Liniger, Dai, Yu, and Van~Gool]{roach}
Zhejun Zhang, Alexander Liniger, Dengxin Dai, Fisher Yu, and Luc Van~Gool.
\newblock End-to-end urban driving by imitating a reinforcement learning coach.
\newblock In \emph{2021 IEEE/CVF International Conference on Computer Vision
  (ICCV)}, pages 15202--15212. IEEE, 2021.

\bibitem[Zhang et~al.(2026{\natexlab{c}})Zhang, Tian, Li, Jing, He, Ye, Pu, and
  Yang]{vira}
Zihao Zhang, Haochen Tian, Tianyu Li, Changhui Jing, Jingliang He, Naisheng Ye,
  Ziyuan Pu, and Zhenjie Yang.
\newblock Do better visual representations always lead to better end-to-end
  autonomous driving?
\newblock \emph{arXiv preprint arXiv:2610.09695}, 2026{\natexlab{c}}.

\bibitem[Zhang et~al.(2026{\natexlab{d}})Zhang, Wang, Zhang, Shuo, Wang, Yang,
  Chen, Heng, Sun, Jiang, et~al.]{trafficaware}
Zongzheng Zhang, Jijun Wang, Saining Zhang, Wang Shuo, Yiru Wang, Hai Yang,
  Yang Chen, Yuwen Heng, Hao Sun, Anqing Jiang, et~al.
\newblock Plug-and-play traffic element awareness for end-to-end autonomous
  driving.
\newblock In \emph{European Conference on Computer Vision}, pages 96--117.
  Springer, 2026{\natexlab{d}}.

\bibitem[Zhao et~al.(2021)Zhao, He, Liang, Huang, Van~den Broeck, and
  Soatto]{sam}
Albert Zhao, Tong He, Yitao Liang, Haibin Huang, Guy Van~den Broeck, and
  Stefano Soatto.
\newblock Sam: Squeeze-and-mimic networks for conditional visual driving policy
  learning.
\newblock In \emph{Conference on robot learning}, pages 156--175. PMLR, 2021.

\bibitem[Zhao et~al.(2024)Zhao, Zhang, Zhao, Chen, Zhang, and Tao]{simdistill}
Haimei Zhao, Qiming Zhang, Shanshan Zhao, Zhe Chen, Jing Zhang, and Dacheng
  Tao.
\newblock Simdistill: Simulated multi-modal distillation for bev 3d object
  detection.
\newblock In \emph{Proceedings of the AAAI conference on artificial
  intelligence}, pages 7460--7468, 2024.

\bibitem[Zheng et~al.(2024)Zheng, Song, Guo, Zhang, and Chen]{genad}
Wenzhao Zheng, Ruiqi Song, Xianda Guo, Chenming Zhang, and Long Chen.
\newblock Genad: Generative end-to-end autonomous driving.
\newblock In \emph{European Conference on Computer Vision}, pages 87--104.
  Springer, 2024.

\bibitem[Zheng et~al.(2025)Zheng, Yang, Xing, Zhang, Zheng, Gao, Li, Zhang,
  Xia, Jia, et~al.]{world4drive}
Yupeng Zheng, Pengxuan Yang, Zebin Xing, Qichao Zhang, Yuhang Zheng, Yinfeng
  Gao, Pengfei Li, Teng Zhang, Zhongpu Xia, Peng Jia, et~al.
\newblock World4drive: End-to-end autonomous driving via intention-aware
  physical latent world model.
\newblock In \emph{2025 IEEE/CVF International Conference on Computer Vision
  (ICCV)}, pages 28632--28642. IEEE, 2025.

\bibitem[Zheng et~al.(2026)Zheng, Chen, Yin, Zhang, Zou, Wang, Zhang, and
  Zhang]{resad}
Zhiyu Zheng, Shaoyu Chen, Haoran Yin, Xinbang Zhang, Jialv Zou, Xinggang Wang,
  Qian Zhang, and Lefei Zhang.
\newblock Resad: Normalized residual trajectory modeling for end-to-end
  autonomous driving.
\newblock In \emph{Proceedings of the IEEE/CVF Conference on Computer Vision
  and Pattern Recognition}, pages 3729--3739, 2026.

\bibitem[Zhou et~al.(2025)Zhou, Lin, Wang, Lu, Bai, Liu, Wang, Geiger, and
  Liao]{hugsim}
Hongyu Zhou, Longzhong Lin, Jiabao Wang, Yichong Lu, Dongfeng Bai, Bingbing
  Liu, Yue Wang, Andreas Geiger, and Yiyi Liao.
\newblock Hugsim: A real-time, photo-realistic and closed-loop simulator for
  autonomous driving.
\newblock \emph{IEEE Transactions on Pattern Analysis and Machine
  Intelligence}, 2025.

\bibitem[Zhou et~al.(2023)Zhou, Liu, Hu, Zhou, and Ma]{unidistill}
Shengchao Zhou, Weizhou Liu, Chen Hu, Shuchang Zhou, and Chao Ma.
\newblock Unidistill: A universal cross-modality knowledge distillation
  framework for 3d object detection in bird's-eye view.
\newblock In \emph{2023 IEEE/CVF Conference on Computer Vision and Pattern
  Recognition (CVPR)}, pages 5116--5125. IEEE, 2023.

\bibitem[Zou et~al.(2025)Zou, Chen, Liao, Zheng, Song, Zhang, Zhang, Liu, and
  Wang]{diffusiondrivev2}
Jialv Zou, Shaoyu Chen, Bencheng Liao, Zhiyu Zheng, Yuehao Song, Lefei Zhang,
  Qian Zhang, Wenyu Liu, and Xinggang Wang.
\newblock Diffusiondrivev2: Reinforcement learning-constrained truncated
  diffusion modeling in end-to-end autonomous driving.
\newblock \emph{arXiv preprint arXiv:2512.07745}, 2025.

\end{thebibliography}
}
\def\arxivversion{}
\clearpage
\ifdefined\arxivversion\else\setcounter{page}{1}\fi
\maketitlesupplementary
\setcounter{section}{0}
\renewcommand{\thesection}{S\arabic{section}}
\setcounter{table}{0}
\renewcommand{\thetable}{S\arabic{table}}
\setcounter{figure}{0}
\renewcommand{\thefigure}{S\arabic{figure}}
\setcounter{equation}{0}
\renewcommand{\theequation}{S\arabic{equation}}
\renewcommand{\theHsection}{S\arabic{section}}
\renewcommand{\theHtable}{S\arabic{table}}
\renewcommand{\theHfigure}{S\arabic{figure}}
\renewcommand{\theHequation}{S\arabic{equation}}

\section*{Overview}
This supplementary material provides our evaluation protocols, additional implementation details, extended NAVSIM-v2 results and ablations, and qualitative comparisons, summarized below.
\begin{center}
  \small
  \setlength{\tabcolsep}{4pt}
  \begin{tabularx}{\columnwidth}{l X r}
    \toprule
    & Content & Main text \\
    \midrule
    \ref{sec:suppl_eval_metrics} & Evaluation metrics & \S\ref{sec:exp_benchmarks} \\
    \ref{sec:suppl_eval_baselines} & Baseline sources & \S\ref{sec:exp_navsim} \\
    \ref{sec:suppl_opt} & Training setup & \S\ref{sec:exp_impl} \\
    \ref{sec:suppl_teacher} & Teacher models & \S\ref{sec:exp_impl} \\
    \ref{sec:suppl_kd} & Probe-Guided BEV KD & \S\ref{sec:method_kd} \\
    \ref{sec:suppl_refiner} & Candidate scoring and refinement & \S\ref{sec:method_refiner} \\
    \ref{sec:suppl_full_metrics} & Full NAVSIM-v2 metrics & \S\ref{sec:exp_navsim} \\
    \ref{sec:suppl_ablation} & Additional ablation studies & \S\ref{sec:exp_ablation} \\
    \ref{sec:suppl_qual} & Additional qualitative results & \S\ref{sec:exp_navsim} \\
    \bottomrule
  \end{tabularx}
\end{center}

\section{Evaluation Protocols}
\label{sec:suppl_eval}

\subsection{Metrics}
\label{sec:suppl_eval_metrics}

\paragraph{PDMS and EPDMS (NAVSIM).}
Following~\cite{navsim,navsimv2}, both NAVSIM-v1 (PDMS) and NAVSIM-v2 (EPDMS) simulate a $4$\,s rollout and combine multiplicative rule penalties $\mathcal{P}$ with weighted behavioral sub-scores $\mathcal{W}$ (\Cref{tab:suppl_metrics}):
\begin{equation}
\mathrm{Score}
= \Big(\prod_{m \in \mathcal{P}} s_m\Big)
  \Big(\frac{\sum_{m \in \mathcal{W}} w_m s_m}{\sum_{m \in \mathcal{W}} w_m}\Big).
\label{eq:suppl_pdms}
\end{equation}
On original scenes, EPDMS filters each sub-score against the human driver ($\tilde{s}_m=1$ if $m(\text{human})=0$).
Because the initial NAVSIM-v2 code did not recompute the aggregate score after this filter, we report both the initial score (EPDMS$^\ast$) and the officially fixed score (EPDMS)\footnote{\url{https://github.com/autonomousvision/navsim/issues/151}}.

\paragraph{Two-Stage \texttt{navhard} Protocol.}
\texttt{navhard}~\cite{navsimv2} applies \cref{eq:suppl_pdms} over two stages: stage~1 evaluates the plan on an original scene, and stage~2 evaluates it on synthetically rendered follow-up scenes weighted by a Gaussian kernel on the distance from the stage-1 rollout endpoint, multiplying the two stage scores.

\paragraph{HD-Score (HUGSIM).}
In HUGSIM~\cite{hugsim}, the ego drives in closed loop over 345 reconstructed pre-challenge routes and is scored at each step $t$, scaled by route completion (RC):
\begin{equation}
\mathrm{HD}
= \mathrm{RC}\cdot\frac{1}{T}\sum_{t=1}^{T}
  s^{\mathrm{NC}}_t\, s^{\mathrm{DAC}}_t\,
  \frac{5\,s^{\mathrm{TTC}}_t + 2\,s^{\mathrm{COM}}_t}{7},
\label{eq:suppl_hd}
\end{equation}
where NC denotes no collision (including static background entities), DAC drivable-area compliance, TTC time to collision, and COM comfort.

\begin{table}[!t]
  \centering
  \caption{Sub-metrics and weights used in NAVSIM-v1 (PDMS) and NAVSIM-v2 (EPDMS) in \cref{eq:suppl_pdms}.}
  \label{tab:suppl_metrics}
  \footnotesize
  \setlength{\tabcolsep}{3.5pt}
  \begin{tabularx}{\columnwidth}{l l|*{2}{>{\centering\arraybackslash}X}}
    \toprule
    Metric & Full Name & PDMS & EPDMS \\
    \midrule
    \multicolumn{4}{l}{\textit{Multiplicative penalties ($\mathcal{P}$)}} \\
    NC & No at-fault Collision & \checkmark & \checkmark \\
    DAC & Drivable Area Compliance & \checkmark & \checkmark \\
    DDC & Driving Direction Compliance & -- & \checkmark \\
    TLC & Traffic Light Compliance & -- & \checkmark \\
    \midrule
    \multicolumn{4}{l}{\textit{Weighted behavioral sub-scores ($\mathcal{W}$, weights $w_m$)}} \\
    TTC & Time to Collision & 5 & 5 \\
    EP & Ego Progress & 5 & 5 \\
    C & Comfort & 2 & -- \\
    LK & Lane Keeping & -- & 2 \\
    HC & History Comfort & -- & 2 \\
    EC & Extended Comfort & -- & 2 \\
    \bottomrule
  \end{tabularx}
\end{table}

\subsection{Baseline Sources}
\label{sec:suppl_eval_baselines}
NAVSIM \texttt{navtest} baselines (\Cref{tab:main_navtest,tab:epdms_navtest}) are taken from the original papers ($^\dagger$ denotes 103k training samples vs.\ our 85k in \Cref{tab:main_navtest}, and unspecified evaluator version listed under EPDMS$^\ast$ in \Cref{tab:epdms_navtest}); \texttt{navhard} baselines (\Cref{tab:navhard}) follow \cite{trafficaware,vira,toad}, with DriveSuprim (ResNet-34) evaluated from its official checkpoint.
HUGSIM baselines (\Cref{tab:hugsim}) are reproduced under the same zero-shot protocol.
All reported \ours results use checkpoints trained for 30 epochs (15 epochs with SimScale 237K).

\section{Additional Implementation Details}
\label{sec:suppl_impl}

\subsection{Training Setup}
\label{sec:suppl_opt}
Front camera images are undistorted and resized from $1920\times1080$ to $768\times432$ with the top 16 rows cropped.
End-to-end student training runs in FP32 with batch size 4 per GPU and 4-step gradient accumulation (global batch 128) using AdamW ($\text{lr}=10^{-4}$, $0.1\times$ for the image backbone), a 3-epoch linear warm-up followed by cosine decay, and gradient-norm clipping at 35.
For the ViT-S variant, we follow DrivoR~\cite{drivor}, resizing inputs to $1148\times672$ without cropping and adapting the frozen DINOv2 ViT-S/14 backbone with rank-32 LoRA on the query and value projections at the base learning rate ($10^{-4}$).
Each teacher refiner ($3.6$M parameters) is trained on the $85{,}109$ \texttt{navtrain} scenes with a global batch of $16$, using AdamW ($\text{lr}=6\times10^{-4}$, weight decay $0.01$), a $500$-step linear warm-up followed by cosine decay to zero.

\paragraph{Loss Weights.}
In \cref{eq:total}, $\mathcal{L}_{\text{base}}$ weights planning, detection/motion, and segmentation by $2, 1, 3$, and $\mathcal{L}_{P_b}$ has weight $0.5$.
For the remaining terms, we set $\lambda_g = 0.18$ (\cref{eq:stream1}), $\lambda_{\text{sib}} = 1$ (\cref{eq:stream2}), $\lambda_{\text{sur}} = 1$ (\cref{eq:stage1_refiner}), and $0.5$ for the KL term in \cref{eq:refiner_kd}, with $\lambda_{\text{lat}}$ adaptively matched to $0.5\times\mathcal{L}_{\text{sur}}$.

\subsection{Teacher Models}
\label{sec:suppl_teacher}
All teachers take the three front cameras, are trained on the training samples of \texttt{navtrain}, and output a $256$-channel BEV feature on the same $100\times100$ grid ($0.64\,\text{m}$ cells) as the student, so teacher and student cells correspond without resampling.
The detection teachers predict 3D boxes of seven object classes, and the mapping teachers segment four map classes (road, walkway, centerline, and crosswalk).
The teachers differ in their additional inputs: BEVFusion~\cite{bevfusion} also takes LiDAR, ReSMap~\cite{resmap} also takes satellite imagery, and BEVFormer~\cite{bevformer} and Mask2Map~\cite{mask2map} take cameras only.

\subsection{Probe-Guided BEV KD}
\label{sec:suppl_kd}
\paragraph{Planning-Grounded Probe.}
In \cref{eq:horizon_attn}, the four attention heads span near-, mid-, far-, and full-horizon zones with corridor widths $\sigma_h \in \{1.5, 2.2, 2.8, 4.5\}\,\text{m}$, and the learnable gate $\gamma_h^{(b)}$ is bounded by a sigmoid.
Each probe $P_b$ is trained online on the frozen teacher BEV with $\mathcal{L}_{\text{sim}}^{(b)} + \mathcal{L}_{\text{cliff}}^{(b)} + \mathcal{L}_{\text{im}}^{(b)} + \mathcal{L}_{\text{offset}}^{(b)}$, combining domain-specific oracle sub-scores ($\{\text{NC}, \text{TTC}, \text{EP}\}$ for $b=\text{det}$; $\{\text{DAC}, \text{EP}, \text{LK}, \text{DDC}\}$ for $b=\text{map}$), path-aligned velocity-cliff contrast, and human trajectory imitation/offset losses, while distillation queries an EMA copy of $P_b$.

\paragraph{Grid and Probe KD.}
In \cref{eq:stream1}, channel importance $w_{\text{ch}}^{(b)}$ is normalized from the probe's key-value projections $W_K, W_V \in \mathbb{R}^{C \times C}$ (scaled by its input LayerNorm weight $g_c$) via $\eta_c = |g_c|\sqrt{\|W_{K,:,c}\|_2^2 + \|W_{V,:,c}\|_2^2}$.
For the spatial weight $w_{\text{cor}}^{(b)}$, we combine the teacher attention across heads into $\bar{A}_{k,u}^{(b)}$ and aggregate over anchors:
\begin{equation}
  m_{\text{prb}}^{(b)}(u) = \sum_{k=1}^{K} \alpha_k^{(b)} \bar{A}_{k,u}^{(b)},
  \label{eq:suppl_masks}
\end{equation}
where $\alpha_k^{(b)}$ weights anchors by ground-truth proximity, uniform coverage, and domain safety risk.
Combining the normalized probe map $m_{\text{prb}}^{(b)}$ with an on-policy Gaussian corridor $m_{\text{on}}$ ($\sigma = 2.4\,\text{m}$) around the top base-planner proposals over a uniform floor yields $w_{\text{cor}}^{(b)}$.
In \cref{eq:stream2}, $\mathcal{L}_{\text{align}}^{(b)}$ combines KL divergence over attention maps $(A_t, A_s)$, $L_2$--cosine distance over normalized features $(z_t, z_s)$, and binary KL over safety predictions $(\hat{\rho}_t, \hat{\rho}_s)$; the sibling term pairs each anchor with nearby faster anchors along the same path via cross-track proximity and applies the same feature distance $\ell(\cdot,\cdot)$, weighted by $\pi_{ij}$ combining anchor priors and oracle safety gaps.

\subsection{Candidate Scoring and Refinement}
\label{sec:suppl_refiner}

\paragraph{Architecture.}
At inference, each of the top-$16$ proposals is expanded with $M=5$ variants, three longitudinal accelerations ($a \in \{-1.0, -0.5, +0.5\}\,\text{m/s}^2$) and two lateral shifts ($\pm 0.5\,\text{m}$), giving $N_c = 96$ candidates.
A two-layer $1\times 1$ adapter and $5\times 5$ average pooling turn the BEV into $400$ global tokens computed once per scene.
Each candidate adds $48$ corridor tokens along its path, each encoding $17$ lateral samples within $\pm 4.8\,\text{m}$, and one trajectory-ego token; a 4-layer decoder then predicts the sub-scores and six lateral offsets.
The final score $S_c$ used at inference (\cref{sec:method_train}) applies the PDM score formula to the refiner sub-scores of candidate $c$, blended with the base-planner score $S_k$ of its parent proposal.

\paragraph{Training.}
Each teacher refiner is trained from scratch offline for $10$ epochs and then frozen, with $R_t^{(\text{det})}$ predicting NC, TTC, EP, and comfort and $R_t^{(\text{map})}$ predicting DAC and EP.
To cover both plausible maneuvers and pass/fail cases without a student planner, each scene redraws $32$ anchors per epoch from the $256$ fixed anchors ranked by distance to the human trajectory: the $8$ nearest, $8$ mid-ranked, and $8$ passing and $8$ failing from the remaining anchors (the human trajectory is used only for this sampling).
These anchors are paired with the five kinematic variants of the $16$ near and mid-ranked anchors, all using labels precomputed by the official NAVSIM scorer.
During end-to-end training, $R_s$ is trained jointly with the student for $30$ epochs on its top-$16$ proposals plus $32$ variants sampled at each step from their $80$ variants.

\paragraph{Surrogate Objective.}
$\mathcal{L}_{\text{sur}}$ in \cref{eq:stage1_refiner} is evaluated on the densely sampled refined trajectory $\tau'_c$ ($0.1$\,s steps over $4$\,s) and sums differentiable penalties for the PDM sub-scores together with an $L_1$ penalty on the displacement from $\tau_c$.
Specifically, collision and time-to-collision penalize smooth box-to-box separation against future agents, drivable-area compliance penalizes excursions via a road signed distance field, ego progress penalizes centerline progress loss, and comfort penalizes exceeding the NAVSIM kinematic limits.

\paragraph{Learned Longitudinal Offset.}
In preliminary experiments, the refiner also predicted a deceleration offset for each trajectory.
After training, it was rarely activated, decelerating in only $2.2\%$ of the \texttt{navtest} scenes.
We therefore removed it and let speed be chosen among the acceleration variants.

\section{Additional Experiments}
\label{sec:suppl_exp}

\begin{table*}[t]
  \centering
  \caption{Full per-stage results on NAVSIM-v2 \texttt{navhard}. Backbones are ResNet-34 unless noted. Unmarked EPDMS: corrected evaluator; $^\dagger$: original evaluator; $^\ddagger$: version unspecified. \textbf{Bold}: best per column within each stage in each group.}
  \label{tab:suppl_navhard_full}
  \footnotesize
  \setlength{\tabcolsep}{3pt}
  \begin{tabularx}{\textwidth}{lc|*{9}{>{\centering\arraybackslash}X}|c}
    \toprule
    Method & Stage & NC$\uparrow$ & DAC$\uparrow$ & DDC$\uparrow$ & TLC$\uparrow$ & EP$\uparrow$ & TTC$\uparrow$ & LK$\uparrow$ & HC$\uparrow$ & EC$\uparrow$ & \cellcolor{gray!20}EPDMS$\uparrow$ \\
    \midrule
    \multicolumn{12}{l}{\textit{Trained on \texttt{navtrain} only}} \\
    \multirow{2}{*}{LTF~\cite{transfuser}} & 1 & 96.2 & 79.5 & 99.1 & 99.5 & \textbf{84.1} & 95.1 & 94.2 & 97.5 & 79.1 & \cellcolor{gray!20} \\
    & 2 & 77.7 & 70.2 & 84.2 & 98.0 & 85.1 & 75.6 & 45.4 & 95.7 & 75.9 & \cellcolor{gray!20}\multirow{-2}{*}{25.1} \\
    \cmidrule(lr){1-12}
    \multirow{2}{*}{DIVER~\cite{diver}} & 1 & 96.4 & 80.2 & 96.0 & 98.8 & 82.1 & 94.2 & 90.6 & 96.5 & 65.2 & \cellcolor{gray!20} \\
    & 2 & 86.4 & 74.9 & 87.9 & 98.7 & 84.1 & 84.5 & 48.8 & 92.6 & 43.4 & \cellcolor{gray!20}\multirow{-2}{*}{26.8$^\ddagger$} \\
    \cmidrule(lr){1-12}
    \multirow{2}{*}{WoTE~\cite{wote}} & 1 & 97.4 & 88.2 & 97.7 & 99.3 & 82.7 & 96.4 & 90.8 & 97.3 & 68.0 & \cellcolor{gray!20} \\
    & 2 & 81.2 & 77.7 & 84.8 & 98.1 & 85.9 & 78.5 & 46.2 & 96.6 & 63.3 & \cellcolor{gray!20}\multirow{-2}{*}{27.9$^\ddagger$} \\
    \cmidrule(lr){1-12}
    \multirow{2}{*}{DiffusionDrive~\cite{diffusiondrive}} & 1 & 96.8 & 86.0 & 98.8 & 99.3 & 84.0 & 95.8 & \textbf{96.7} & 97.6 & 79.6 & \cellcolor{gray!20} \\
    & 2 & 80.1 & 72.8 & 84.4 & 98.4 & 85.9 & 76.6 & 46.4 & 96.3 & 72.8 & \cellcolor{gray!20}\multirow{-2}{*}{30.5} \\
    \cmidrule(lr){1-12}
    \multirow{2}{*}{iPad~\cite{ipad}} & 1 & 96.2 & 94.9 & 96.8 & 99.6 & 82.0 & 95.8 & 94.2 & 97.8 & 42.2 & \cellcolor{gray!20} \\
    & 2 & 83.6 & 83.2 & 84.8 & 97.7 & 85.4 & 79.7 & 46.8 & 95.2 & 38.9 & \cellcolor{gray!20}\multirow{-2}{*}{34.7} \\
    \cmidrule(lr){1-12}
    \multirow{2}{*}{World4Drive~\cite{world4drive}} & 1 & 97.3 & 89.1 & 97.6 & 99.7 & 60.5 & 96.8 & 87.7 & 93.1 & 60.0 & \cellcolor{gray!20} \\
    & 2 & \textbf{91.4} & 82.0 & 91.0 & 98.5 & 53.1 & \textbf{90.6} & 52.3 & 93.3 & 62.8 & \cellcolor{gray!20}\multirow{-2}{*}{34.9$^\ddagger$} \\
    \cmidrule(lr){1-12}
    \multirow{2}{*}{RAP {\scriptsize (DINOv3-H+)}~\cite{rap}} & 1 & 97.1 & 94.4 & 98.8 & 99.8 & 83.9 & 96.9 & 94.7 & 96.4 & 66.2 & \cellcolor{gray!20} \\
    & 2 & 83.2 & 83.9 & 87.4 & 98.0 & 86.9 & 80.4 & 52.3 & 95.2 & 52.4 & \cellcolor{gray!20}\multirow{-2}{*}{39.6} \\
    \cmidrule(lr){1-12}
    \multirow{2}{*}{DriveSuprim {\scriptsize (ViT-L)}~\cite{drivesuprim}} & 1 & 96.4 & 94.0 & 99.3 & 99.3 & 83.1 & 95.6 & \textbf{96.7} & 97.6 & 63.1 & \cellcolor{gray!20} \\
    & 2 & 84.4 & 85.7 & 89.9 & 98.0 & \textbf{88.5} & 79.6 & 53.5 & 96.5 & 51.7 & \cellcolor{gray!20}\multirow{-2}{*}{42.4} \\
    \cmidrule(lr){1-12}
    \multirow{2}{*}{GuideFlow + Scorer {\scriptsize (R34 + V2-99)}~\cite{guideflow}} & 1 & 97.8 & 97.1 & \textbf{100.0} & \textbf{100.0} & 81.4 & 98.5 & 91.4 & 92.8 & 34.2 & \cellcolor{gray!20} \\
    & 2 & 87.3 & \textbf{92.3} & \textbf{98.0} & 96.9 & 75.8 & 85.5 & \textbf{59.3} & 95.4 & 53.5 & \cellcolor{gray!20}\multirow{-2}{*}{46.7$^\dagger$} \\
    \cmidrule(lr){1-12}
    \multirow{2}{*}{CLOVER {\scriptsize (ViT-S)}~\cite{clover}} & 1 & \textbf{99.4} & \textbf{98.0} & 99.9 & \textbf{100.0} & 75.7 & \textbf{98.9} & 94.4 & 97.1 & 56.0 & \cellcolor{gray!20} \\
    & 2 & 89.8 & 88.2 & 93.2 & \textbf{99.0} & 74.2 & 87.7 & 52.6 & 97.0 & 57.3 & \cellcolor{gray!20}\multirow{-2}{*}{48.3$^\ddagger$} \\
    \cmidrule(lr){1-12}
    \rowcolor{cvprblue!10}
    & 1 & 98.1 & 97.3 & 99.4 & \textbf{100.0} & 77.4 & 97.8 & 94.4 & \textbf{100.0} & \textbf{88.4} & \cellcolor{cvprblue!20} \\
    \rowcolor{cvprblue!10}
    \multirow{-2}{*}{\ours{} {\scriptsize (ViT-S)}} & 2 & 91.1 & 87.5 & 90.3 & 98.6 & 76.2 & 88.7 & 51.6 & \textbf{97.8} & \textbf{86.9} & \cellcolor{cvprblue!20}\multirow{-2}{*}{\textbf{51.3}} \\
    \midrule
    \multicolumn{12}{l}{\textit{With additional training data}} \\
    \multirow{2}{*}{DrivoR {\scriptsize (ViT-S)}~\cite{drivor} + SimScale~\cite{simscale} (134K)} & 1 & 99.1 & 98.2 & 99.3 & \textbf{99.8} & 75.4 & 98.7 & 94.9 & 97.6 & 70.2 & \cellcolor{gray!20} \\
    & 2 & 92.3 & 91.6 & 97.3 & 99.1 & 75.7 & 90.6 & 56.1 & \textbf{98.4} & 44.7 & \cellcolor{gray!20}\multirow{-2}{*}{54.6} \\
    \cmidrule(lr){1-12}
    \multirow{2}{*}{DriveZero-Scale {\scriptsize (ViT-L)}~\cite{drivezero} + SimScale (237K)} & 1 & 98.7 & \textbf{99.3} & \textbf{100.0} & 99.3 & 76.5 & 98.4 & 95.3 & 97.1 & 44.4 & \cellcolor{gray!20} \\
    & 2 & 94.6 & \textbf{95.6} & \textbf{97.7} & 98.4 & 76.2 & 92.7 & \textbf{59.9} & 96.1 & 44.0 & \cellcolor{gray!20}\multirow{-2}{*}{57.1$^\ddagger$} \\
    \cmidrule(lr){1-12}
    \multirow{2}{*}{FPD-Drive-Pro {\scriptsize (ViT-S)}~\cite{fpddrive} + generated (158.8K)} & 1 & \textbf{99.8} & 98.0 & 99.9 & \textbf{99.8} & \textbf{77.0} & \textbf{99.3} & \textbf{96.2} & 97.3 & 59.6 & \cellcolor{gray!20} \\
    & 2 & \textbf{95.4} & 92.8 & 95.1 & \textbf{99.3} & 80.5 & \textbf{93.5} & 59.0 & 96.8 & 47.1 & \cellcolor{gray!20}\multirow{-2}{*}{58.1$^\ddagger$} \\
    \cmidrule(lr){1-12}
    \rowcolor{cvprblue!10}
    & 1 & 98.2 & 98.2 & 98.7 & \textbf{99.8} & 76.3 & 97.6 & 95.6 & \textbf{100.0} & \textbf{87.6} & \cellcolor{cvprblue!20} \\
    \rowcolor{cvprblue!10}
    \multirow{-2}{*}{\ours{} {\scriptsize (ViT-S)} + SimScale (237K)} & 2 & 94.2 & 93.6 & 93.3 & 98.3 & \textbf{81.4} & 91.8 & 57.0 & 96.5 & \textbf{72.5} & \cellcolor{cvprblue!20}\multirow{-2}{*}{\textbf{58.6}} \\
    \bottomrule
  \end{tabularx}
\end{table*}

\begin{table*}[!t]
  \centering
  \caption{Ablation of Probe-Guided BEV KD on the base planner without the trajectory refiner, on NAVSIM-v2 \texttt{navtest} (ResNet-34). \textbf{Bold}: best per column.}
  \label{tab:suppl_bevkd}
  \small
  \setlength{\tabcolsep}{3pt}
  \begin{tabularx}{\textwidth}{cc|*{9}{>{\centering\arraybackslash}X}|c}
    \toprule
    Probe KD & Grid KD & NC$\uparrow$ & DAC$\uparrow$ & DDC$\uparrow$ & TLC$\uparrow$ & EP$\uparrow$ & TTC$\uparrow$ & LK$\uparrow$ & HC$\uparrow$ & EC$\uparrow$ & \cellcolor{gray!20}EPDMS$\uparrow$ \\
    \midrule
    -- & -- & 98.5 & 96.6 & 99.3 & \textbf{99.8} & 85.9 & 98.0 & 95.1 & 99.5 & \textbf{85.1} & \cellcolor{gray!20}88.3 \\
    \checkmark & -- & 98.7 & 96.6 & 99.4 & \textbf{99.8} & 87.3 & 98.3 & 96.4 & \textbf{99.9} & 83.9 & \cellcolor{gray!20}88.8 \\
    -- & \checkmark & 98.7 & 96.9 & 99.5 & \textbf{99.8} & 87.5 & 98.2 & 96.4 & \textbf{99.9} & 83.9 & \cellcolor{gray!20}89.1 \\
    \checkmark & \checkmark & \textbf{99.2} & \textbf{97.1} & \textbf{99.6} & \textbf{99.8} & \textbf{87.7} & \textbf{98.7} & \textbf{97.1} & \textbf{99.9} & 84.5 & \cellcolor{gray!20}\textbf{90.1} \\
    \bottomrule
  \end{tabularx}
\end{table*}

\begin{table}[!t]
  \centering
  \caption{Comparison of BEV alignment strategies in Grid KD within the full \ours model (ResNet-34), where only the BEV alignment method is changed. EPDMS$^\ast$: original evaluator; EPDMS: corrected evaluator. \textbf{Bold}: best per column.}
  \label{tab:suppl_naive_kd}
  \footnotesize
  \setlength{\tabcolsep}{3pt}
  \resizebox{\columnwidth}{!}{%
  \begin{tabular}{l|cc|cc}
    \toprule
    & \multicolumn{2}{c|}{\texttt{navtest}} & \multicolumn{2}{c}{\texttt{navhard}} \\
    \cmidrule(lr){2-3} \cmidrule(lr){4-5}
    \multirow{-2}{*}{BEV Alignment} & EPDMS$^\ast\uparrow$ & EPDMS$\uparrow$ & EPDMS$^\ast\uparrow$ & EPDMS$\uparrow$ \\
    \midrule
    Uniform & 87.8 & 92.1 & 38.6 & 41.8 \\
    DistillBEV-style~\cite{distillbev} & 88.2 & 92.0 & 39.6 & 43.3 \\
    Probe-Guided (Ours) & \textbf{88.4} & \textbf{92.3} & \textbf{42.4} & \textbf{45.7} \\
    \bottomrule
  \end{tabular}%
  }
\end{table}

\subsection{Full NAVSIM-v2 Metrics}
\label{sec:suppl_full_metrics}
\Cref{tab:suppl_navhard_full} reports full per-stage EPDMS sub-metrics on \texttt{navhard}, grouped by training data and sorted by EPDMS within each group (showing the best configuration for multi-variant methods).
Baseline results are from the original papers except LTF~\cite{trafficaware}, DiffusionDrive~\cite{vira}, iPad and RAP~\cite{toad}, WoTE~\cite{idol}, and World4Drive~\cite{drivefuture}; DriveSuprim is evaluated from its official checkpoint, and GuideFlow + Scorer uses an additional V2-99 scorer with a modified scoring strategy.
Trained on \texttt{navtrain} only, \ours{} (ViT-S) achieves 51.3 EPDMS, outperforming all \texttt{navtrain}-only baselines (including CLOVER at 48.3 and GuideFlow + Scorer at 46.7).
With additional SimScale (237K) training data, \ours{} (ViT-S) further reaches 58.6 EPDMS, achieving the highest score across all compared methods.

\subsection{Ablation Studies}
\label{sec:suppl_ablation}

\paragraph{Probe-Guided BEV Distillation.}
To isolate BEV distillation from the trajectory refiner, we ablate both BEV streams on the base planner on NAVSIM-v2 \texttt{navtest} (\Cref{tab:suppl_bevkd}).
Probe KD mainly improves progress (EP) and lane keeping (LK), whereas Grid KD mainly improves drivable-area compliance (DAC) and progress.
The two streams are complementary: combining both reaches 90.1 EPDMS versus 88.3 without distillation.

\paragraph{Probe-Guided vs.\ Other BEV Alignment Strategies.}
Within the full model, we compare probe-guided weighting in Grid KD against uniform alignment and a DistillBEV-style~\cite{distillbev} ground-truth foreground mask (\Cref{tab:suppl_naive_kd}).
For the DistillBEV-style baseline, foreground cells are ground-truth 3D boxes weighted by inverse box area ($1/A_i$) for detection and ground-truth map elements (drivable area, road boundaries, lanes, and crosswalks) for mapping, with background weight $0.1$.
Probe-guided weighting achieves the highest EPDMS on both \texttt{navtest} and \texttt{navhard}, with a substantially larger margin on \texttt{navhard}.

\paragraph{Number of Variants.}
\Cref{tab:suppl_variants} varies the variants added to each of the top-$16$ proposals.
Without variants, the refiner only rescores and laterally corrects the $16$ proposals, reaching 91.5 EPDMS on \texttt{navtest} and 42.9 on \texttt{navhard}.
Our five variants raise these to 92.3 and 45.7, with the larger gain on \texttt{navhard}.
Twelve variants, which add combined longitudinal--lateral variants and increase the candidates to $208$, bring no further gain (92.2 and 45.1), so we keep $M=5$.

\paragraph{Refiner Architecture.}
We replace our refiner with the residual-DiT refiner and scorer of FPD-Drive~\cite{fpddrive}, keeping the base planner, BEV KD, training data, and schedule fixed (\Cref{tab:suppl_refiner_arch}).
Each of the top-$16$ proposals is paired with five DiT samples ($96$ candidates per scene, matching ours), using $8\times8$ average-pooled BEV tokens as scene context and distilling from teacher refiners trained on the same teacher BEVs with PDM-selected safe trajectories.
Despite using $7.4\times$ more refiner parameters ($26.8$M vs.\ $3.6$M), the FPD-Drive refiner reaches 91.2 / 43.4 EPDMS on \texttt{navtest} / \texttt{navhard} (close to rescoring $16$ proposals without variants), whereas \ours reaches 92.3 / 45.7.

\begin{table}[!ht]
  \centering
  \caption{Effect of the trajectory variants added to the top-$16$ proposals of the full \ours model (ResNet-34) on NAVSIM-v2. $M$: variants per proposal; $N_c = 16(1+M)$: candidates per scene.  \textbf{Bold}: best per column.}
  \label{tab:suppl_variants}
  \footnotesize
  \setlength{\tabcolsep}{3.5pt}
  \begin{tabularx}{\columnwidth}{c|l|c|*{2}{>{\centering\arraybackslash}X}}
    \toprule
    & & & \texttt{navtest} & \texttt{navhard} \\
    \multirow{-2}{*}{$M$} & \multirow{-2}{*}{Variant set} & \multirow{-2}{*}{$N_c$} & EPDMS$\uparrow$ & EPDMS$\uparrow$ \\
    \midrule
    0 & -- & 16 & 91.5 & 42.9 \\
    5 & 3 accel.\ + 2 lateral (Ours) & 96 & \textbf{92.3} & \textbf{45.7} \\
    12 & 4 accel.\ + 4 lateral + 4 mix & 208 & 92.2 & 45.1 \\
    \bottomrule
  \end{tabularx}
\end{table}

\begin{table}[!ht]
  \centering
  \caption{Comparison of refiner architectures in the \ours pipeline (ResNet-34) on NAVSIM-v2. The refiner of FPD-Drive~\cite{fpddrive}, a distillation-based end-to-end planner with a trajectory refiner, is placed at the position of our refiner. \textbf{Bold}: best per column.}
  \label{tab:suppl_refiner_arch}
  \footnotesize
  \setlength{\tabcolsep}{3.5pt}
  \begin{tabularx}{\columnwidth}{l|c|*{2}{>{\centering\arraybackslash}X}}
    \toprule
    & & \texttt{navtest} & \texttt{navhard} \\
    \multirow{-2}{*}{Refiner} & \multirow{-2}{*}{Refiner Parameter Size} & EPDMS$\uparrow$ & EPDMS$\uparrow$ \\
    \midrule
    FPD-Drive~\cite{fpddrive} & 26.8M & 91.2 & 43.4 \\
    \ours & 3.6M & \textbf{92.3} & \textbf{45.7} \\
    \bottomrule
  \end{tabularx}
\end{table}

\subsection{Additional Qualitative Results}
\label{sec:suppl_qual}
\begin{figure*}[p]
    \centering
    \includegraphics[width=0.85\textwidth]{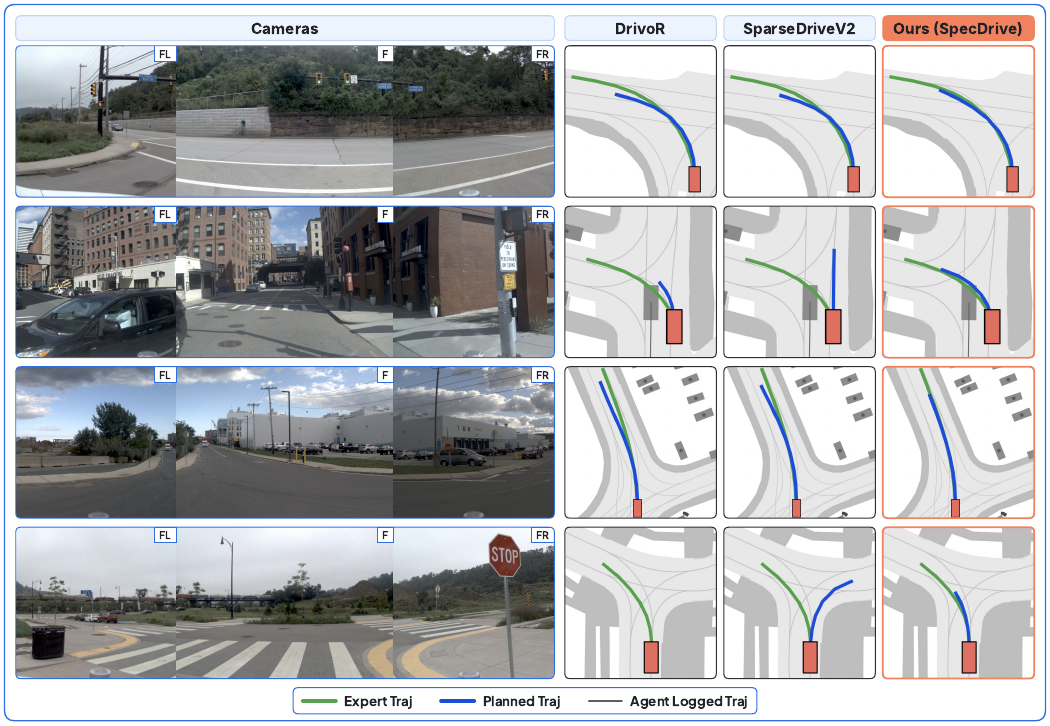}\\[1pt]
    {\small (a) Intersections}\\[6pt]
    \includegraphics[width=0.85\textwidth]{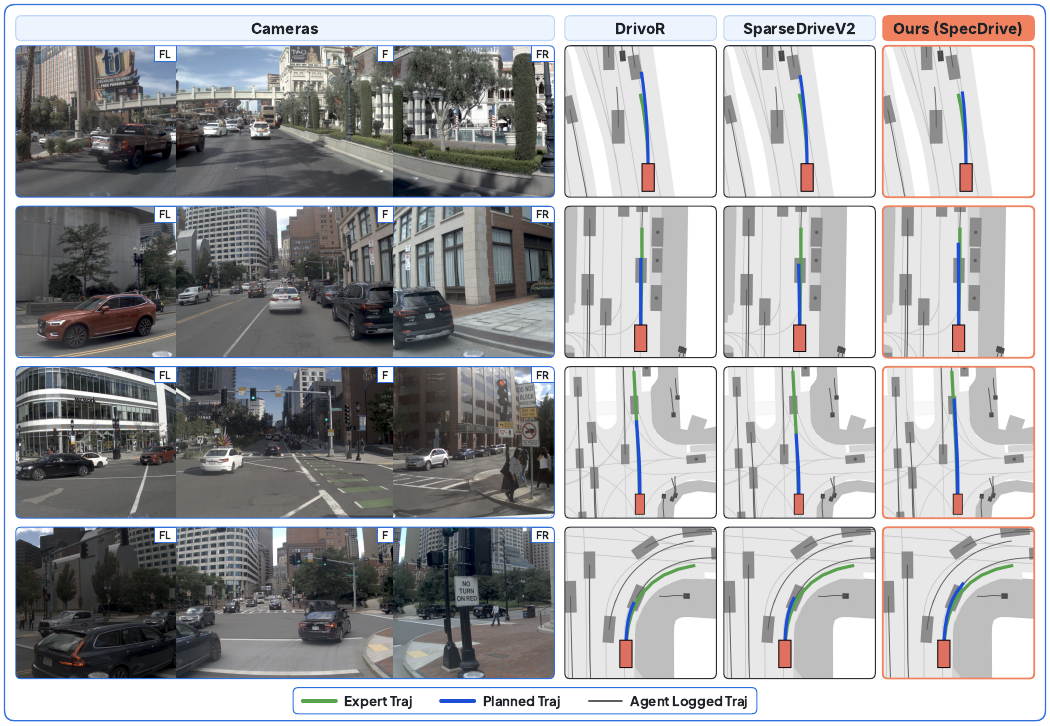}\\[1pt]
    {\small (b) Complex urban traffic}
    \caption{\textbf{Additional qualitative comparison with SOTA models on NAVSIM.} DrivoR, SparseDriveV2, and \ours (a) at intersections and (b) in complex urban traffic. Each row shows one scene.}
    \label{fig:supp_qual_a}
\end{figure*}

\begin{figure*}[p]
    \centering
    \includegraphics[width=0.85\textwidth]{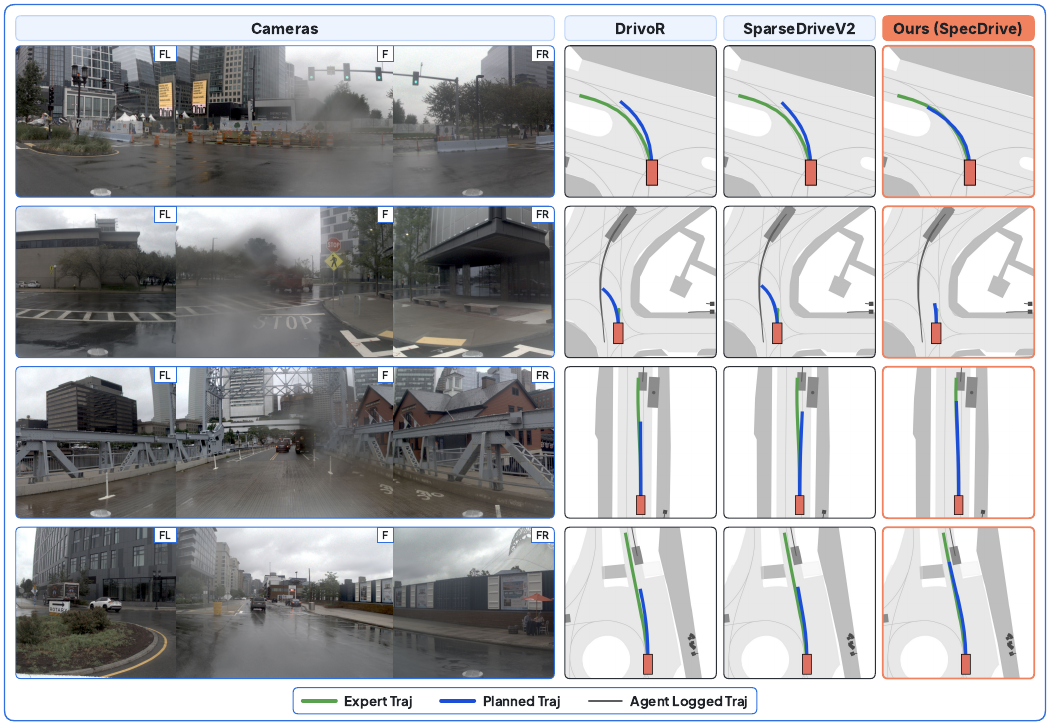}\\[1pt]
    {\small (a) Adverse weather}\\[6pt]
    \includegraphics[width=0.85\textwidth]{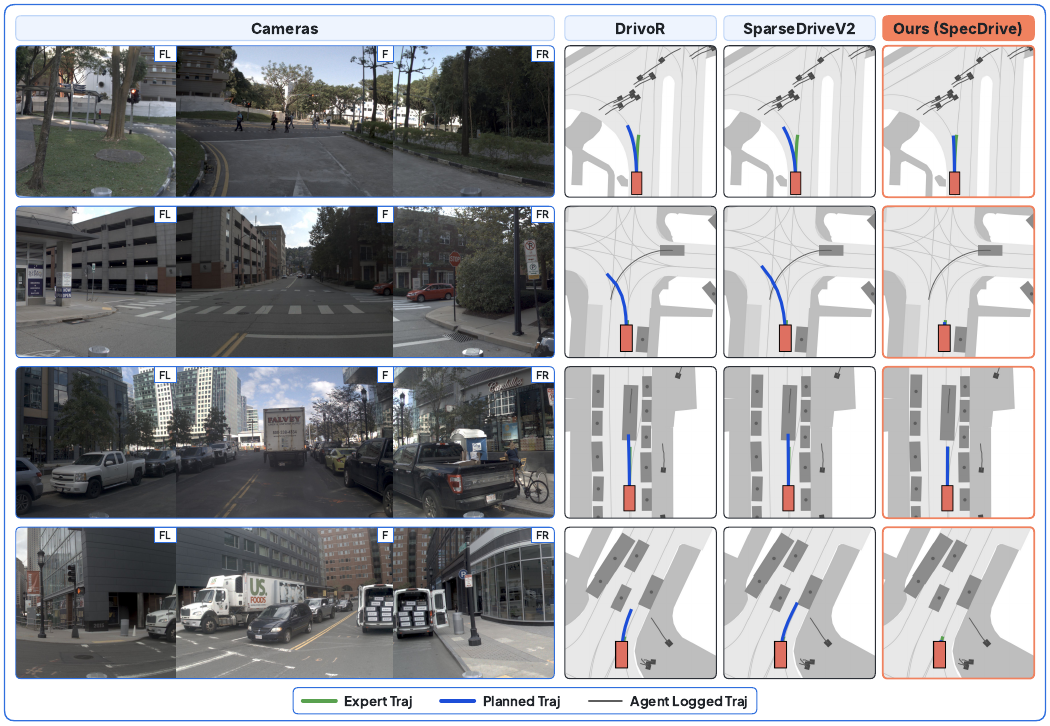}\\[1pt]
    {\small (b) Interactions with surrounding agents}
    \caption{\textbf{Additional qualitative comparison with SOTA models on NAVSIM.} DrivoR, SparseDriveV2, and \ours (a) in adverse weather and (b) in interactions with surrounding agents.}
    \label{fig:supp_qual_b}
\end{figure*}

We extend the qualitative comparison in \S\ref{sec:exp_navsim} to 16 NAVSIM scenes, grouped into four scenario types. \Cref{fig:supp_qual_a} covers intersections and complex urban traffic, where planners must choose a path and determine how far to advance. \Cref{fig:supp_qual_b} covers adverse weather (rain) and interactions with surrounding agents, such as pedestrians and nearby vehicles. In every scene, the front-left, front, and front-right camera views show the traffic context, and the BEV panels compare the trajectories planned by DrivoR, SparseDriveV2, and \ours against the expert trajectory.

\end{document}